\documentclass[twoside,11pt]{article}
\usepackage{amsmath}
\usepackage{amsthm}
\usepackage{xcolor}
\usepackage{tikz}
\usepackage{pgfplots}
\pgfplotsset{compat=1.17}
\usepackage{blindtext}
\usepackage[preprint]{jmlr2e}
\usepackage{booktabs}
\usepackage{adjustbox}
\usepackage{units}
\usepackage{caption}
\usepackage{newfloat}
\usepackage{algorithm}
\usepackage{algpseudocode}
\usepackage{lastpage}
\usepackage{mathtools}

\DeclareMathOperator{\Prob}{\mathbb{P}}
\DeclareMathOperator{\E}{\mathbb{E}}
\DeclareMathOperator{\OCE}{OCE}

\DeclareMathOperator{\CVaR}{CVaR}
\DeclareMathOperator{\Var}{Var}
\newcommand{\ProbStar}{\Prob^{\star}}
\newcommand{\leb}{\left[}
\newcommand{\rib}{\right]}

\newcommand{\Hil}{\mathcal{H}}

\newcommand{\inner}[2]{\left\langle #1,\,#2\right\rangle}

\newcommand{\Xcal}{\mathcal{X}}
\newcommand{\Wcal}{\mathcal{W}}
\newcommand{\Ncal}{\mathcal{N}}
\newcommand{\R}{\mathbb{R}}
\newcommand{\defeq}{\triangleq}
\newtheorem{assumption}{Assumption}

\definecolor{rsbo}{RGB}{215,25,28}
\definecolor{gpucb}{RGB}{31,119,180}
\definecolor{rahbo}{RGB}{255,127,14}
\definecolor{random}{RGB}{44,160,44}
\definecolor{rhokg}{RGB}{140,86,75}
\definecolor{apxcvarkg}{RGB}{227,119,194}

\begin{document}

\title{Risk-Sensitive Bayesian Optimization with\\ Unknown Random Covariates}

\author{\name Wenjie Xu \email wenjie.xu@epfl.ch \\
       \addr 
       School of Engineering \\
      \'Ecole polytechnique f\'ed\'erale de Lausanne \\
       Lausanne, Switzerland
       \AND
       \name Yu Chen \email chenyu23@mails.tsinghua.edu.cn \\
       \name Longbo Huang \email longbohuang@tsinghua.edu.cn  
       \\
       \addr  Institute for Interdisciplinary Information Sciences \\
       Tsinghua University \\
       Beijing, China}

\maketitle

\begin{abstract}
We study risk-sensitive Bayesian optimization when each evaluation depends on an uncontrollable random environmental variable whose distribution is unknown. Unlike existing approaches that focus on particular risk measures or assume access to a known and manipulable environmental variable distribution, our setting is fully online: at each round the decision is chosen before the environmental variable is observed, and the variable is then sampled from its unknown population distribution. We use optimized certainty equivalents (OCEs), a broad class that includes mean, CVaR, and entropic risk, to provide a unified treatment of risk-sensitive objectives. We propose an optimistic plug-in algorithm that combines an RKHS confidence set with the empirical distribution of previously observed environmental variables. We establish a high-probability cumulative-regret bound in terms of the metric entropy of the RKHS ball and the maximum information gain. For squared-exponential kernels, the resulting rate is of order $\tilde{\mathcal O}(\sqrt{T})$; for Mat\'ern kernels, the rate depends explicitly on the smoothness and the dimension of the augmented decision--variable space. We also develop a finite-dimensional formulation of the optimistic OCE step and discuss computationally tractable special cases.
\end{abstract}

\begin{keywords}
Bayesian optimization, risk-sensitive optimization, optimized certainty equivalent, regret analysis, unknown covariate distribution
\end{keywords}

\section{Introduction}
\label{sec:intro}

Bayesian optimization (BO) provides a principled framework for optimizing
expensive-to-evaluate black-box functions using a limited number of
evaluations. It has been successfully applied to hyperparameter optimization,
scientific discovery, and engineering design
\citep{snoek2012practical,frazier2018tutorial}. Most BO methods, however,
optimize either the function value itself or its conditional expectation.
This focus is inadequate when the outcome depends on an uncontrolled
random covariate and the decision maker is concerned with adverse
tail outcomes.

Specifically, consider a black-box function $f(x,W)$, where $x\in\mathcal X$
is a controllable decision variable and $W$ is a random covariate that cannot be
manipulated by the optimizer. The quantity of interest is then not a
deterministic function of $x$, but a risk functional
\[
x\mapsto \rho[f(x,W)],
\]
where $\rho$ maps a random variable to a scalar measure of risk. Such
settings arise, for example, when optimizing a control policy under
uncertain operating conditions or when making financial decisions
under volatile markets. In these applications, optimizing
the mean response can lead to decisions with poor tail behaviour.

An existing way to accommodate a broad range of risk preferences is through
\textbf{O}ptimized \textbf{C}ertainty \textbf{E}quivalents (\textbf{OCE}s) \citep{ben2007old}. For an
appropriate utility function $u$, an OCE admits an auxiliary-variable
representation of the form
\begin{equation}
\rho(Y)
\coloneqq
\sup_{\lambda\in\mathbb R}
\left\{
\lambda+\mathbb E[u(Y-\lambda)]
\right\},
\label{eq:oce_intro}
\end{equation}
where the choice of $u$ determines the risk measure.
This formulation encompasses several standard risk
measures, including CVaR and entropic risk, and is attractive
for optimization because it reduces the risk functional to an expectation
over a scalar auxiliary variable. We thus adopt OCEs as a unified
framework, avoiding the need to design a separate acquisition
rule for each risk measure.

A further challenge is that the distribution of $W$ is seldom known.
Existing risk-sensitive BO methods usually assume the input distribution
is known, or specify it through a nominal model or ambiguity set.
This assumption is unrealistic when the random covariate is generated
by the environment.  Moreover, many works assume access to an
offline sampler for $W$, which is unrealistic when the optimizer has no ability to draw from the population
distribution offline. For example, when tuning a building control strategy,
the distribution of future weather is not available a priori and cannot
be manipulated by the optimizer; it must be inferred from observations
collected during operation.

We therefore study a purely online setting. At round $t$, the
optimizer selects $x_t$, after which an uncontrollable covariate
$w_t\sim\ProbStar_W$ is observed and a noisy evaluation
\[
y_t=f(x_t,w_t)+\xi_t
\]
is obtained. The covariate observations serve two purposes: they
determine the realized function evaluations and provide the empirical
distribution used to estimate the risk functional. The resulting problem
therefore couples uncertainty about the black-box function with statistical
uncertainty about the distribution of the random covariate.

Our goal is to develop a unified BO framework that addresses both sources of
uncertainty while accommodating a broad class of OCE risk measures. Specifically, we make
the following contributions:
\begin{itemize}
    \item \textbf{A generic risk-sensitive BO algorithm.}
    We develop an optimistic BO algorithm for OCE objectives when the
    distribution of the random covariate is unknown and cannot be
    sampled offline. The method combines an RKHS surrogate for the joint
    function $f(x,w)$ with an empirical OCE estimator based on the observed
    covariates.

    \item \textbf{A finite-sample regret analysis.}
    We establish a high-probability regret bound for the proposed method.
    The bound separates the uncertainty associated with learning the
    black-box function from the error incurred by estimating the OCE using
    the empirical covariate distribution. The former is characterized by
    the information gain of the kernel, while the latter is controlled
    through a uniform empirical-OCE concentration bound. We then specialize the information-theoretic bound to commonly used kernels,
    obtaining sublinear regret rates under mild assumptions.

    \item \textbf{Empirical evaluation.}
    We evaluate the proposed method on a set of synthetic benchmarks with
    $x$-$w$ coupling and a risk-sensitive portfolio management benchmark. We compare against risk-neutral and risk-specific BO baselines.  Experimental results show that our method achieves up to $27.7\times$ lower cumulative regret in terms of risk-sensitive objective as compared to risk-neutral GP-UCB~\citep{srinivas2012information}.
    Furthermore, per-run wall-clock times show that our algorithm introduces only a mild computational overhead compared to the GP-UCB baseline.
\end{itemize}


\section{Related Work}
\label{sec:related}

Our work relates to risk-sensitive BO, contextual and non-stationary BO,
robust BO, and kernelized bandits. The key distinction is that we
combine risk-sensitive optimization with an \emph{unknown and uncontrollable}
covariate distribution that \emph{can only be learned online}.

\paragraph{Risk-sensitive Bayesian optimization.}
Several BO methods incorporate risk directly into the
acquisition function. Variance-aware approaches optimize objectives
combining the posterior mean and variance
\citep{makarova2021risk}, while other methods target tail
criteria such as value-at-risk or conditional value-at-risk
\citep{nguyen2021value,nguyen2021optimizing}. These methods target
specific risk criteria or specific probabilistic models.

In contrast, our OCE-based formulation treats a broad class of risk
measures in a unified way. The random input
distribution is unknown and is learned online from covariate observations.
Consequently, the empirical distribution itself becomes part of the optimization
problem, and its estimation error must be accounted for in both the
algorithm and the regret analysis.

\paragraph{Contextual Bayesian optimization.}
Contextual BO studies optimization problems in which the objective depends
on an observed context. The GP-UCB framework was extended to contextual
settings by \citet{krause2011contextual}, with subsequent work addressing safe, constrained, and cost-aware variants
\citep{fiducioso2019safe,xu2023vacbo,
xu2023pdcbo,ramesh2022movement}.

Our problem admits an augmented-space formulation on $(x,w)$ and is
thus related to contextual BO. The key distinction is that the context is
not merely side information observed before choosing $x_t$: its unknown
population distribution directly determines the risk functional being
optimized. The learner must therefore estimate both the black-box function
on the joint space and the distribution against which the risk functional is
evaluated.

\paragraph{Non-stationary Bayesian optimization.}
Another related literature considers objectives that vary with time.
For example, \citet{bogunovic2016time} and \citet{zhou2021tvbo} develop GP
bandit methods for time-varying objectives, while other works study
variation-budget formulations and non-stationary bandits
\citep{besbes2014stochastic,cheung2019hedging}.

Our setting is different in that the underlying function $f(x,w)$ is
stationary. The randomness arises from the sequentially observed covariate
$W$, whose distribution is unknown but fixed. Thus, our analysis does not
model temporal variation of the objective itself. Extensions to a
time-varying covariate distribution would constitute a different problem.

\paragraph{Robust and distributionally robust Bayesian optimization.}
Robust BO typically protects against worst-case perturbations of the input,
while distributionally robust BO optimizes against distributions in a
prespecified ambiguity set. Examples include robust optimization over
input perturbations \citep{yang2023efficient,oliveira2019uncertain} and
distributionally robust BO based on MMD ambiguity sets
\citep{kirschner2020drbo}.

Our formulation is complementary to this literature. Rather than assuming a
nominal distribution and optimizing over a prescribed ambiguity set, we
observe samples from an unknown population distribution and use their
empirical distribution to estimate the OCE. The resulting statistical error
is therefore endogenous to the online optimization procedure. Moreover,
our objective is a general OCE rather than a worst-case expectation.

\paragraph{Kernelized bandits and concentration.}
The theoretical analysis builds on self-normalized concentration inequalities
for kernelized bandits \citep{abbasi2011improved,chowdhury2017kernelized}
and the information-gain analysis underlying GP-UCB
\citep{srinivas2012information}. These tools control the uncertainty in the
unknown function. We complement them with a uniform concentration argument
for the empirical OCE over the RKHS function class and the auxiliary
variable. This additional term is necessary because the distribution of
$W$ is not known and must be estimated from the same online observations
used by the optimizer.

Thus, relative to existing kernelized bandit analyses, our main technical
challenge is the interaction between function uncertainty and empirical
risk estimation under an uncontrolled covariate distribution.

\section{Problem Statement}
We consider the following risk-sensitive Bayesian optimization problem.
\begin{equation}
   \max_{x\in\mathcal{X}}\; \rho\leb f(x,W)\rib,
\end{equation}
where $f$ is a potentially non-convex black-box function, $x\in\mathbb{R}^d$ is the controllable decision variable, and $W\sim\Prob^\star_W$ is an uncontrollable random covariate with unknown ground-truth distribution $\Prob^\star_W$. The risk metric $\rho$ maps a random variable to a scalar that captures the risk-sensitive value of $f(x,W)$. In this paper we adopt the class of optimized certainty equivalents (OCEs)~\citep{ben2007old}, defined in Eq.~\eqref{eq:oce_def}.
\begin{equation}
    \rho\leb f(x,W)\rib=\operatorname{OCE}^u(f(x, W))\defeq\sup_{\lambda\in\mathbb{R}}\{\lambda+\E[u(f(x,W)-\lambda)]\},
    \label{eq:oce_def}
\end{equation}
where the expectation $\E$ is taken over the randomness in $W$.
Table~\ref{tab:pop_oce} lists several standard OCEs and their utility functions, covering the mean, entropic risk, CVaR, and mean-variance.

\begin{table}[htbp]
\caption{Popular OCEs and the corresponding utility functions, where $Y$ is assumed to be a continuous random variable. For $\operatorname{CVaR}$, the quantile function $q(\alpha)=\min \left\{y \mid F_Y(y) \geq \alpha\right\}$ where $F_Y$ is the cumulative distribution function of $Y$ and $[-y]_{+}=\max \{-y, 0\}$.
}
\label{tab:pop_oce}
\centering
\begin{tabular}{lll}
\hline Name & $\mathrm{OCE}^u(Y)$ & Utility function $u$ \\
\hline Mean & $\mathbf{E}[Y]$ & $u(r)=r$ \\
Entropic risk & $\frac{1}{\beta} \log \mathbf{E}\left[e^{\beta Y}\right] (\beta<0)$ & $u_\beta(r)=\frac{1}{\beta} e^{\beta r}-\frac{1}{\beta}$ \\
CVaR & $\mathbf{E}[Y \mid Y \leq q(\alpha)]$ & $u_\alpha(r)=-\frac{1}{\alpha}[-r]_{+}$ \\
Mean-Variance & $\mathbf{E}[Y]-c \cdot \operatorname{Var}(Y)$ & $u_c(r)=\frac{1}{4 c} 1\left\{r>\frac{1}{2 c}\right\}+\left(r-c r^2\right) 1\left\{r \leq \frac{1}{2 c}\right\}$ \\
\hline
\end{tabular}
\end{table}

At each round $t$, we first select $x_t$, and then a random $w_t$ is generated by sampling from the distribution $\Prob^\star_W$. We then observe both the environmental covariate $w_t$ and the corresponding noisy outcome $y_t=f(x_t,w_t)+\xi_t$, where $\xi_t$ is the observation noise.

\subsection{Assumptions}
\label{sec:assump}
We make the following assumptions throughout the theoretical analysis. All proofs to the theoretical results are deferred to the appendices.

\begin{assumption}[Black-box function]
\label{assum:basic}
The decision space $\mathcal X\subset\mathbb R^d$ and covariate support
$\mathcal W\subset\mathbb R^m$ are compact. The unknown function satisfies
$f\in\mathcal H$ and $\|f\|_{\mathcal H}\le B$, where $\mathcal{H}$ is a reproducing kernel Hilbert space equipped with kernel function $k:\mathbb R^{d+m}\times\mathbb R^{d+m}\to\mathbb R$.  
\end{assumption}

\begin{assumption}[Covariate model]
\label{assum:covar}
The covariates $w_t$ are drawn i.i.d.\ from
$\ProbStar_W$ and are independent of the observation noise $\xi_t$.
\end{assumption}

\begin{assumption}[Filtration and observation noise]
\label{assum:noise}
Let $\mathcal F_t:=\sigma\{(x_s,w_s,y_s):s\le t\}$ denote the information
available after observing $y_t$, and let
$\mathcal G_t:=\sigma(\mathcal F_{t-1},x_t,w_t)$ denote the information
available immediately before observing $y_t$. The decision $x_t$ is
$\mathcal F_{t-1}$-measurable, and $\exists R>0$ such that the observation noise $\xi_t$ satisfies
$\mathbb E[\exp(\theta\xi_t)\mid\mathcal G_t]\le
\exp(\theta^2R^2/2)$ for all $\theta\in\mathbb R$.
\end{assumption}
Here, $\mathcal G_t$ contains all observations available before $y_t$ is
revealed: it includes the past data, the current decision $x_t$, and the
currently realized covariate $w_t$. Thus the conditional sub-Gaussian
condition is imposed at the moment immediately before observing the noisy
response $y_t$.

\begin{assumption}[Kernel regularity]
\label{assum:kernel_lipschitz}
The kernel function is
normalized so that $$\sup_{z\in\mathcal X\times\mathcal W} k(z,z)\le1\;\;.$$ Furthermore, there exists $L_k<\infty$ such that
\begin{equation}
\left\|k((x,w),\cdot)-k((x',w),\cdot)\right\|_{\mathcal H}
\le L_k\|x-x'\|,
\qquad \forall x,x'\in\mathcal X,\;w\in\mathcal W.
\label{eq:kernel_feature_lipschitz}
\end{equation}
\end{assumption}
Consequently, $\tilde f\in\mathcal B_f, x,x^\prime\in\mathcal X, w\in\mathcal W$, $|\tilde f(x, w)-\tilde f(x^\prime, w)|\leq\|\tilde{f}\|_\mathcal{H}\|k((x,w),\cdot)-k((x^\prime, w),\cdot)\|_\mathcal{H}\leq BL_k\|x-x^\prime\|$, i.e., every $\tilde f\in\mathcal B_f$ is uniformly Lipschitz in $x$
with $L_x:=BL_k$. 
Assumption~\ref{assum:kernel_lipschitz} is mild as shown in Lem.~\ref{lem:common_kernel_lipschitz}.

\begin{lemma}[Kernel regularity for common kernels]
\label{lem:common_kernel_lipschitz}
 Assumption~\ref{assum:kernel_lipschitz}
holds for the following kernels on compact domains: (i) linear kernels;
(ii) squared-exponential kernels; and (iii) Mat\'ern kernels with smoothness
parameter $\nu>1$. In each case, $L_k$ can be chosen uniformly over $x,x'\in\mathcal X$ and $w\in\mathcal W$.
\end{lemma}

\begin{assumption}[Slope conditions of OCEs]
\label{assum:grad}
 The utility function $u$ in the definition of OCE is concave, and there exists $z_+, z_-\in\mathbb{R}$, where $z_+\geq z_-$, such that,
\begin{enumerate}
    \item $\forall z\geq z_+,d\in\partial u(z)$, we have $d\leq 1$.
    \item $\forall z\leq z_-, d\in\partial u(z)$, we have $d\geq 1$.
\end{enumerate}

Furthermore, we assume there exists $L_u>0$ such that, for all $z_1,z_2\in[-2B+z_-,\,2B+z_+]$,
   \begin{equation}
       |u(z_1)-u(z_2)|\leq L_u|z_1-z_2|.
   \end{equation}
\end{assumption}

For later use, define the compact OCE auxiliary-variable interval
\begin{equation}
\label{eq:lambda_interval}
\lambda_{\rm lb}:=-B-z_+,
\qquad
\lambda_{\rm ub}:=B-z_-.
\end{equation}

The slope conditions in Assumption~\ref{assum:grad} control the tail
behaviour of $u$: for large positive inputs the marginal utility is at
most one, while for large negative inputs it is at least one. These
conditions allow the auxiliary OCE variable to be restricted to the
finite interval $[\lambda_{\rm lb},
\lambda_{\rm ub}]$ in Eq.~\eqref{eq:lambda_interval} without loss of the
optimum for the problem in Eq.~\eqref{eq:oce_def}. As shown in Lem.~\ref{lem:utility_reg}, this is a mild regularity assumption satisfied by all standard
OCE utilities (mean, entropic, CVaR, and mean-variance).
\begin{lemma}
\label{lem:utility_reg}
 The utility functions corresponding to the OCEs of mean, entropic risk, CVaR, and mean-variance all satisfy the assumption~\ref{assum:grad}.
\end{lemma}

\begin{table}[t]
\centering
\caption{Main notation used throughout the paper.}
\label{tab:notation}
\begin{tabular}{ll}
\toprule
Symbol & Meaning \\
\midrule
$\mathcal X,\mathcal W$ & decision and covariate spaces \\
$f$ & unknown ground-truth black-box function \\
$\eta$ & RKHS regularization parameter \\
$\lambda$ & OCE auxiliary variable \\
$\beta_t$ & RKHS confidence radius \\
$s_t(z)$ & normalized RKHS confidence width \\
$\sigma_t(z)$ & computable kernel posterior standard deviation \\
$\gamma_T$ & maximum information gain \\
$L_u$ & Lipschitz constant of the utility on the relevant interval \\
$L_k,L_x$ & kernel and induced function Lipschitz constants \\
$\mathcal B_f$ & RKHS ball of radius $B$ \\
$\alpha_t$ & empirical-OCE confidence factor \\
\bottomrule
\end{tabular}
\end{table}

\section{Surrogate Model}
\subsection{Confidence Set of the Black-Box Function}

In this subsection, we construct a high-probability confidence set for the
unknown joint black-box function $f\in\Hil$ using the self-normalized concentration machinery of \citet{abbasi2011improved,chowdhury2017kernelized}.  Because the kernel is defined on $\mathcal{X}\times\mathcal{W}$, throughout
this subsection, we write every evaluation input as the augmented
variable $z:=(x,w)\in\mathcal{X}\times\mathcal{W}$ and denote its
feature by $\phi(z):=k(z,\cdot)\in\Hil$. To construct a confidence set in the RKHS, we (1)~introduce the regularized
least-squares estimator $\hat f_t$ as the center of the confidence set,
(2)~show that the ground-truth function $f$ lies in a self-normalized
function-space ellipsoid, and (3)~derive the corresponding pointwise
confidence interval.  All proofs are deferred to
Appendix~\ref{app:sncs-thm}.

\paragraph{Regularized least-squares estimator.}
At round $t$, let $z_s:=(x_s,w_s)$ for $s=1,\ldots,t-1$ denote the past
augmented inputs.  The regularized least-squares estimator $\hat f_t\in\Hil$ is defined by
\[
\hat f_t
\;:=\;
\arg\min_{g\in\Hil}\Bigl\{\sum_{s=1}^{t-1}(y_s-g(z_s))^{2}+\eta\|g\|_{\Hil}^{2}\Bigr\}.
\]
By the representer theorem~\citep{scholkopf2001generalized}, the minimizer has a finite kernel
expansion
\[
\hat f_t(\cdot)=\sum_{s=1}^{t-1}\alpha_s\,k(z_s,\cdot),
\qquad
\alpha=(K_{t-1}+\eta I_{t-1})^{-1}y_{1:t-1},
\]
where $K_{t-1}=[k(z_i,z_j)]_{i,j\le t-1}$ and $I_{t-1}$ is the identity matrix in $\mathbb R^{(t-1)\times(t-1)}$.  Define the regularized
covariance operator
\[
V_t:=\eta I_{\Hil}+\sum_{s=1}^{t-1}\phi(z_s)\otimes\phi(z_s),
\]
where $I_\Hil$ is the identity operator in $\Hil$ and $\otimes$ is defined as $(g\otimes h)(\star):=\inner{h}{\star}g$ for $g,h,\star\in\Hil$. Define the realized information-gain quantity
\begin{equation}
\label{eq:max_inf_gain}
\gamma_t :=\frac{1}{2}\log\det\!\bigl(I_{t-1}+\eta^{-1}K_{t-1}\bigr)\;.
\end{equation}
Thus, all round-$t$ posterior quantities $(\hat f_t,V_t,\gamma_t)$ are computed from the $t-1$ observations available before $w_t$ is realized.

The next result, proved in Appendix~\ref{app:sncs-thm}, provides the
function-space foundation of our surrogate model.

\begin{theorem}[Self-normalized confidence set]
\label{thm:sncs}
Under Assumptions~\ref{assum:basic} and~\ref{assum:noise}, let
$\delta_t:=6\delta/(\pi^2t^2)$, where $\delta\in(0,1)$, for $t\ge1$, and define
\begin{equation*}
\beta_t:=B\sqrt{\eta}+R\sqrt{2\bigl(\gamma_t+\log\tfrac{1}{\delta_t}\bigr)}.
\end{equation*}
Then, with probability at least $1-\delta$, simultaneously for all rounds
$t\ge1$,
\begin{equation*}
\|\hat f_t-f\|_{V_t}\le\beta_t.
\end{equation*}
\end{theorem}

Hence, we can construct the confidence set
\begin{equation*}
\mathcal{C}_t:=\bigl\{\tilde{f}\in\Hil:\|\tilde{f}-\hat f_t\|_{V_t}\le\beta_t\bigr\}.
\end{equation*}
Thm.~\ref{thm:sncs} implies that the ground-truth black-box function $f\in\mathcal{C}_t$.

Projecting the function-space ellipsoid onto a single evaluation direction gives the pointwise confidence bound.

\begin{lemma}[Pointwise confidence interval]
\label{lem:sncs-pw}
Under the same setting as Theorem~\ref{thm:sncs}, on the
high-probability event $f\in\mathcal{C}_t$, for every
$z\in\mathcal{X}\times\mathcal{W}$,
\[
|f(z)-\hat f_t(z)|\le\frac{\beta_t}{\sqrt{\eta}}\,\sigma_t(z),
\]
where $\sigma_t^2(z):=k(z,z)-k_{t-1}(z)^\top(K_{t-1}+\eta I_{t-1})^{-1}k_{t-1}(z)$, and $k_{t-1}(z)\coloneqq (k(z_i, z))_{i\in[t-1]}$.
\end{lemma}



The proof, given in Appendix~\ref{app:sncs-lem}, rewrites the evaluation error
in the $V_t$-geometry and applies Cauchy--Schwarz inequality. 

\subsection{Plug-In Estimator for OCE}
A natural approach to estimating the OCE is to plug the empirical
distribution $\hat{\Prob}_t$ into the definition of the risk functional.
For any Borel set $\mathcal{S}\subset \mathbb{R}^m$, $\hat{\Prob}_t$ is defined as
\begin{equation}
    \hat{\Prob}_t(w\in\mathcal{S})=\frac{1}{t-1}\sum_{\tau\in[t-1]}\mathbf{1}_{w_\tau\in\mathcal{S}},
\end{equation}
where the indicator function $\mathbf{1}_{w_\tau\in\mathcal{S}}$ takes value $1$ if $w_\tau\in\mathcal{S}$ and $0$ otherwise.

The plug-in estimator for any $\tilde{f}\in\mathcal{B}_f$ is then
\begin{equation}
    \hat{\rho}_t(x|\tilde f)=\OCE^u(\tilde f(x,W_{\hat{\Prob}_t}))=\sup_{\lambda\in\mathbb R}\left\{\lambda+\E\left[u(\tilde f(x,W_{\hat{\Prob}_t})-\lambda)\right]\right\},
\end{equation}
where $W_{\hat{\Prob}_t}$ follows the empirical distribution $\hat{\Prob}_t$. Intuitively, as more samples of $w$ are collected, $\hat{\Prob}_t$ converges to $\ProbStar_W$, and the plug-in estimator converges to the population quantity $\operatorname{OCE}^u(\tilde f(x,W_{\ProbStar}))$. The following lemma quantifies this convergence in high probability.


\begin{lemma}[Uniform empirical-OCE approximation]
\label{lem:oce_conf}
Suppose that Assumptions~\ref{assum:basic},
\ref{assum:covar}, \ref{assum:kernel_lipschitz}, and
\ref{assum:grad} hold. Let
\[
C_u:=
\sup_{\lambda\in[-B-\lambda_{\rm ub},\,B-\lambda_{\rm lb}]}
|u(\lambda)|
\quad\text{and}\quad
d_{\mathcal X}
\coloneqq
\sup_{x,x'\in\mathcal X}\|x-x'\|.
\]
Let $\mathcal N_\infty(\mathcal B_f,T^{-1/2})$ denote the
$T^{-1/2}$-covering number of $\mathcal B_f$ under
$\|\cdot\|_\infty$. For $\delta>0$, set
\[
\delta_t:=\frac{2\delta}{3t(t+1)},\qquad t\ge2.
\]
Then, with probability at least $1-\delta$, simultaneously for all
$t=2,\ldots,T$,
\begin{equation}
\sup_{\substack{x\in\mathcal X\\\tilde f\in\mathcal B_f}}
\left|
\operatorname{OCE}^u(\tilde f(x,W_{\hat{\Prob}_t}))
-\operatorname{OCE}^u(\tilde f(x,W_{\ProbStar}))
\right|
\leq
\frac{\alpha_t}{\sqrt{t-1}},
\label{eq:oce_conf_covering}
\end{equation}
where
\begin{equation}
\alpha_t
=
1+3L_u+2L_uL_x
+
C_u\sqrt{
2\log\!\left[
\frac{2\mathcal N_\infty(\mathcal B_f,T^{-1/2})}{\delta_t}
(1+2d_{\mathcal X}t)^d
\left(
1+(\lambda_{\rm ub}-\lambda_{\rm lb})t
\right)
\right]
}.
\label{eq:raw_alpha_t}
\end{equation}
\end{lemma}

\section{Algorithm and Theoretical Analysis}
Our algorithm, \textbf{RSBO} (\textbf{R}isk-\textbf{S}ensitive \textbf{B}ayesian \textbf{O}ptimization), interleaves three steps per round: constructing an RKHS confidence set around the function estimate, building the empirical OCE from historical covariates, and solving an optimistic auxiliary problem to select the next query point.  The full procedure is shown in Alg.~\ref{alg:rsbo}.

\begin{algorithm}[htbp!]
\caption{\textbf{R}isk-\textbf{S}ensitive \textbf{B}ayesian \textbf{O}ptimization with Optimistic Plug-In Estimator}
\label{alg:rsbo}
\begin{algorithmic}[1]

\normalsize
\State Choose an arbitrary $x_1\in\mathcal X$, observe $w_1$ and $y_1=f(x_1,w_1)+\xi_1$, and construct $\mathcal C_2$.
\For{$t=2,\ldots,T$}
 \State $\tilde{f}_t, x_t=\arg\max_{\tilde{f}\in\mathcal{C}_t\cap\mathcal B_f,\,x\in\mathcal{X}}\operatorname{OCE}^u(\tilde{f}(x, W_{\hat{\Prob}_t}))$, where $\hat{\Prob}_t$ is the empirical distribution over $\{w_1,\ldots,w_{t-1}\}$. \label{alg_line:opt_aux}
 \State Observe $w_t$ sampled from $\Prob^\star_W$ and $y_t=f(x_t, w_t)+\xi_t$.
 \State Update the confidence set to $\mathcal{C}_{t+1}$ using $(x_t,w_t,y_t)$.
\EndFor
\end{algorithmic}
\end{algorithm}

We use the notation $x^\star=\arg\max_{x\in\mathcal X}\operatorname{OCE}^u(f(x,W_{{\Prob}^\star}))$. The cumulative regret is
\begin{equation}
R_T:=\sum_{t=1}^T\left[\operatorname{OCE}^u(f(x^\star,W_{{\Prob}^\star}))-\operatorname{OCE}^u(f(x_t,W_{{\Prob}^\star}))\right].
\end{equation}
We also introduce the instantaneous regret,
\begin{equation}
r_t:=\left[\operatorname{OCE}^u(f(x^\star,W_{{\Prob}^\star}))-\operatorname{OCE}^u(f(x_t,W_{{\Prob}^\star}))\right].
\end{equation}

The regret analysis decomposes the instantaneous regret into three sources
of error: empirical-distribution error, optimism, and function-estimation
error. For $t\ge2$, adding and subtracting the empirical OCE values at
$(f,x^\star)$ and $(\tilde f_t,x_t)$ yields
\begin{align}
r_t={}&\underbrace{\bigl[\operatorname{OCE}^u(f(x^\star,W_{{\Prob}^\star}))
-\operatorname{OCE}^u(f(x^\star,W_{\hat{\Prob}_t}))\bigr]}_{\text{empirical-distribution error over $f$ and $x^\star$}}\\
&+\underbrace{\bigl[\operatorname{OCE}^u(f(x^\star,W_{\hat{\Prob}_t}))
-\operatorname{OCE}^u(\tilde f_t(x_t,W_{\hat{\Prob}_t}))\bigr]}_{\text{optimism term}\;\leq\; 0}\\
&+\underbrace{\bigl[\operatorname{OCE}^u(\tilde f_t(x_t,W_{\hat{\Prob}_t}))
-\operatorname{OCE}^u(\tilde f_t(x_t,W_{{\Prob}^\star}))\bigr]}_{\text{empirical-distribution error over $\tilde{f}_t$ and $x_t$}}\\
&+\underbrace{\bigl[\operatorname{OCE}^u(\tilde f_t(x_t,W_{{\Prob}^\star}))
-\operatorname{OCE}^u(f(x_t,W_{{\Prob}^\star}))\bigr]}_{\text{function-estimation error}},
\label{eq:regret-decomp-highlevel}
\end{align}
where $\tilde{f}_t, x_t$ is the optimal solution of the auxiliary problem
in line \ref{alg_line:opt_aux} of Alg.~\ref{alg:rsbo}; the optimism term
is therefore nonpositive on the confidence event. The two
empirical-distribution error terms are controlled by
Lem.~\ref{lem:oce_conf}, while the fourth term is controlled by the RKHS
confidence width and a martingale bound for fresh covariates. Detailed
one-step and cumulative bounds appear in Appendix~\ref{app:regret-decomp}.

\begin{theorem}[Cumulative regret]
\label{thm:cumu_reg_bound} Suppose the assumptions in Sec.~\ref{sec:assump} hold.
Fix $\delta\in(0,1)$, with probability at least $1-\delta$,
\begin{equation}
R_T=\mathcal O\left(\alpha_T\sqrt T+L_u\beta_T\sqrt{T\gamma_T}+BL_u\sqrt{T\log(1/\delta)}\right),
\end{equation}
where $\alpha_T$ is as given in Lem.~\ref{lem:oce_conf}, $\beta_T$ is as given in Thm.~\ref{thm:sncs}, and $\gamma_T$ is the maximum information gain as defined in Eq.~\eqref{eq:max_inf_gain}.
\end{theorem}
The first term $\alpha_T\sqrt{T}$ captures the cost of learning the unknown covariate distribution from historical samples and is unique to our setting; the second term $L_u\beta_T\sqrt{T\gamma_T}$ matches the standard GP-UCB regret up to the risk-sensitivity factor $L_u$.  When the covariate distribution is known, we can replace $\hat{\mathbb{P}}_t$ with $\ProbStar_W$ in line~\ref{alg_line:opt_aux} of the Alg.~\ref{alg:rsbo} and the bound reduces to the familiar $\tilde{\mathcal O}(\sqrt{T\gamma_T})$ rate of risk-neutral GP-UCB.

\begin{theorem}[Kernel-Specific Regret Bounds]
\label{thm:kernel_specific}Suppose the assumptions in Sec.~\ref{sec:assump} hold. Let $D:=d+m$ to denote the dimension of the joint input $(x,w)$. Fix $\delta\in(0,1)$, with probability at least $1-\delta$,
\begin{enumerate}
\item If $k$ is a linear kernel, $R_T=\mathcal {{O}}(\sqrt T\log T)$;
\item If $k$ is a squared-exponential kernel, $R_T=\mathcal {{O}}(\sqrt T(\log T)^{D+1})$;
\item If $k$ is a Mat\'ern kernel with smoothness $
\nu$, where $\nu>D(D+1)/2$,
\[
R_T=\mathcal {{O}}\left(T^{\frac12+\frac{D}{4
\nu}}\sqrt{\log T}+T^{\frac12+\frac{D(D+1)}{2
\nu+D(D+1)}}\log T\right);
\]
\end{enumerate}
\end{theorem}

\section{Computational Implementation}
The optimistic decision step of Alg.~\ref{alg:rsbo} is
\[
\tilde{f}_t,\,x_t\in\arg\max_{\tilde f\in\mathcal{C}_t\cap\mathcal B_f,\,x\in\mathcal{X}}
\operatorname{OCE}^{u}\!\bigl(\tilde f(x,\,W_{\hat{\Prob}_t})\bigr).
\]
This section shows how to reduce it to a finite-dimensional
optimization problem by exploiting the structure of the confidence
ellipsoid $\mathcal{C}_t$ together with the empirical distribution.  Throughout, we use the notations of augmented variable
$z=(x,w)\in\mathcal{X}\times\mathcal{W}$ and the historical data
$\mathcal{D}_{t-1}=\{(x_s,w_s,y_s)\}_{s=1}^{t-1}$.

\subsection{Finite-dimensional Reduction}

At round $t$, before $w_t$ is realized, the algorithm has access to
$\mathcal{D}_{t-1}$.  With the plug-in empirical covariate distribution $\hat{\Prob}_t$, the optimistic step is
\begin{equation}
\label{eq:opt-oce-empirical}
\begin{aligned}
\tilde{f}_t,\,x_t\in\arg\max_{\tilde f\in\mathcal{C}_t\cap\mathcal B_f,\,x\in\mathcal{X}}\;
\sup_{\lambda\in[\lambda_{\rm lb},\lambda_{\rm ub}]}\Bigl\{\,
\lambda+\frac{1}{t-1}\sum_{s=1}^{t-1}
u\!\bigl(\tilde f(x,w_s)-\lambda\bigr)\Bigr\}.
\end{aligned}
\end{equation}
The restriction to the compact interval
$[\lambda_{\rm lb},\lambda_{\rm ub}]$ is the same one established in Eq.~\eqref{eq:lambda_interval}; it does not change the
supremum because the utility $u$ is concave with bounded left/right
slopes.


For a candidate $x$, define the augmented variable
$g_s\defeq\tilde f(x,w_s)\in\R, s\in[t-1]$ and collect
\[
g=\begin{bmatrix}\tilde f(x, w_1)\\ \vdots \\ \tilde f(x, w_{t-1})\end{bmatrix}
,
\qquad
\mu_t(x)=\begin{bmatrix}\hat f_t(x,w_1)\\ \vdots \\ \hat f_t(x,w_{t-1})\end{bmatrix}.
\]
The OCE objective depends on $\tilde f$ \emph{only through these $t-1$
values} $g$, so the infinite-dimensional optimization over
$\tilde f\in\mathcal{C}_t$ can be replaced by a finite-dimensional
optimization over $g\in\R^{t-1}$.


The confidence set of $g$ is the projection of the intersection
set $\mathcal C_t\cap \mathcal B_f$ to $\{k((x, w_s),\cdot)\}_{s=1}^{t-1}$. This projection is an ellipsoid. For computational tractability, we relax the projection of intersection to the intersection of projection.

The projected ellipsoid of $\mathcal{C}_t$ is
\begin{equation}
\label{eq:ellipsoid-image}
(g-\mu_t(x))^{\!\top}\,\Sigma_t(x)^{-1}\,(g-\mu_t(x))\le\beta_t^2,
\end{equation}
where
\begin{align*}
\Sigma_t(x)&=\frac{1}{\eta}\left[K_{x,t}-L_{x,t}(K_{t-1}+\eta I_{t-1})^{-1}L_{x,t}^{\top}\right],\\ \qquad K_{x,t}&=(k((x, w_{i}),(x, w_j)))_{i,j\in[t-1]},\quad L_{x,t}=(k((x, w_{i}),(x_j, w_j)))_{i,j\in[t-1]}.
\end{align*}

Similarly, the projected ellipsoid of $\mathcal{B}_f$ is
\begin{equation}
\label{eq:rkhs-ball-image}
g^{\!\top}\,K_{x,t}^{-1}g\le B^2.
\end{equation}



\subsection{Solving the Finite-dimensional Optimization Problem}

For readability, we first present the finite-dimensional computation assuming that the matrices appearing below are positive definite. Numerical
issues caused by singular or ill-conditioned matrices are treated separately
in Appendix~\ref{app:numerical-stability}.

For fixed $x$ and after finite-dimensional projection, Eq.~\eqref{eq:opt-oce-empirical} becomes
\begin{equation}
\label{eq:inner-problem}
\begin{aligned}
\max_{g\in\R^{t-1},\;\lambda\in\R}\quad&
\lambda+\frac{1}{t-1}\sum_{s=1}^{t-1}u(g_s-\lambda)\\
\text{s.t.}\quad&(g-\mu_t(x))^{\!\top}\Sigma_t(x)^{-1}(g-\mu_t(x))\le\beta_t^{2},\\
& g^\top K_{x,t}^{-1}g\le B^2,\\
&\lambda_{\rm lb}\le\lambda\le\lambda_{\rm ub}.
\end{aligned}
\end{equation}

Denote the optimal value of the Problem~\eqref{eq:inner-problem} by $U_t^{\rm OCE}(x)$. The full optimistic decision is
then
\[
x_t=\arg\max_{x\in\mathcal X}U_t^{\rm OCE}(x).
\]

For each fixed $x$, Problem~\eqref{eq:inner-problem} is convex (concave
maximization over convex constraints): the objective is jointly concave
in $(g,\lambda)$ because $u$ is concave, and both quadratic constraints
and the interval constraint on $\lambda$ define convex sets. A global
optimum can therefore be computed to numerical accuracy via standard
convex-optimization methods. The outer value function $U_t^{\rm OCE}(x)$
need not be concave in $x$, but it can be optimized approximately by grid
search, multistart refinement, or another cheap global-search routine
without evaluating the expensive ground-truth function. Alternatively, one can
jointly optimize over $x$ and the inner variables via a generic nonlinear
programming solver with multiple starting points.



\subsection{Tractable special cases with common OCEs}
\paragraph{Mean OCE ($u(r)=r$).}
For the mean utility, the auxiliary variable $\lambda$ cancels from the
objective, and the relaxed inner problem reduces to a convex program problem with linear objective and ellipsoid constraints.
\begin{equation*}
\label{eq:inner-problem-mean}
\begin{aligned}
\max_{g\in\R^{t-1}}\quad&
\frac{1}{t-1}\sum_{s=1}^{t-1}g_s\\
\text{s.t.}\quad&(g-\mu_t(x))^{\!\top}\Sigma_t(x)^{-1}(g-\mu_t(x))\le\beta_t^{2},\\
& g^\top K_{x,t}^{-1}g\le B^2.
\end{aligned}
\end{equation*}

\paragraph{CVaR ($u_{\alpha}(r)=-\frac{1}{\alpha}[-r]_{+}$, $\alpha\in(0,1]$).}
Introduce auxiliary variables $q_s\ge 0$ with $q_s\ge \lambda-g_s$ so
that $[\lambda-g_s]_{+}=q_s$.  The inner problem becomes a convex
quadratically constrained linear program
\[
\begin{aligned}
\max_{g,\lambda,q}\quad&\lambda-\frac{1}{\alpha n}\sum_{s=1}^{n} q_s\\
\text{s.t.}\quad&(g-\mu_t(x))^{\!\top}\Sigma_t(x)^{-1}(g-\mu_t(x))\le\beta_t^{2},\; g^\top K_{x,t}^{-1}g\le B^2, \\
&q_s\ge\lambda-g_s,\quad q_s\ge 0,\quad
\lambda_{\rm lb}\le\lambda\le\lambda_{\rm ub}.
\end{aligned}
\]

\paragraph{Entropic OCE ($u_{\beta}(r)=\frac{1}{\beta}e^{\beta r}-\frac{1}{\beta}$, $\beta<0$).}
The inner problem is
\[
\max_{g,\lambda}\;
\lambda+\frac{1}{\beta n}\sum_{s=1}^{n}e^{\beta(g_s-\lambda)}-\frac{1}{\beta},
\]
subject to the same ellipsoid and box constraints.

\paragraph{Mean-Variance OCE.}
For the mean-variance OCE, the piecewise nature of $u_c$ can be
handled by introducing a binary indicator $\iota_s\in\{0,1\}$ per
scenario, with $\iota_s=1$ exactly when $g_s-\lambda\le 1/(2c)$.
The inner problem then splits into a quadratically constrained
quadratic program over the active branch together with the constant
contribution $1/(4c)$ from inactive scenarios.  In practice, this can be solved via branch-and-bound or alternating optimization over
$\lambda$ and the indicators.


\section{Experiments}
We evaluate the proposed RSBO algorithm against risk-neutral and
risk-specific baselines on two families of benchmarks:
\begin{itemize}
\item \emph{Synthetic benchmarks} (Sec. \ref{exp:synth}): three test
      functions (\emph{sinejoint}, \emph{branin}, \emph{sixhump})
      whose $x$-$w$ coupling makes the OCE optimum potentially depend on the covariate distribution.  Each is run under mean,
      CVaR$(\alpha{=}0.2)$, and entropic$(\beta{=}{-5})$ OCEs.
\item \emph{Financial portfolio} (Sec. \ref{exp:portfolio}): a 2-D
      \emph{Portfolio} benchmark with a fat-tailed asset and
      a covariate that shifts the expected returns, run under the
      same three OCEs.
\end{itemize}
Sec.~\ref{exp:wallclock} reports per-run wall-clock times across
all baselines.  Unless stated otherwise we use
$n_{\rm init}=3$ initial samples and $T=25$ decision rounds, averaged
over $5$ random seeds; regret is reported as mean $\pm 1.96\,\textrm{std}/\sqrt{5}$
where $\textrm{std}$ is the sample standard deviation over the $5$ seeds
(a 95\% Gaussian confidence interval).  The experiments use a
Mat\'ern-$5/2$ kernel function over the augmented input
$(x,w)\in\mathcal X\times\mathcal W$ with RKHS radius $B=2$, noise
proxy $\eta=0.1^2$, and confidence-failure probability $\delta=0.1$.
Ground-truth optimum $x^\star$ is computed by a dense grid search
($61$ points per dimension).  The ground-truth risk-sensitive
objective is approximated via Monte Carlo method over
$\Wcal_{\rm eval} = \{w_1,\ldots,w_M\}$ of $M = 50{,}000$ i.i.d.\
draws from $\ProbStar_W$:
$$\OCE^u(f(x,W))\approx \max_{\lambda\in\mathbb R}\Bigl\{\lambda +\frac1M\sum_{s=1}^M u\bigl(f(x,w_s)-\lambda\bigr)\Bigr\}.$$

\paragraph{Baselines.} We compare against three baselines adapted to the
unknown-covariate setting.
\begin{itemize}
  \item \emph{GP-UCB}~\citep{srinivas2012information}. The classical
        risk-neutral upper-confidence-bound acquisition function.  To enforce the
        paper's protocol that $w_t$ is uncontrollable and revealed \emph{after} the query,
        we fit an \emph{x-only} GP (no $w$ input) and absorb the
        $w$-induced variance $\Var_W[f(x,W)]$ into the predictive
        variance of this \emph{x-only} GP.
  \item \emph{RAHBO}~\citep{makarova2021risk}. Risk-averse
        heteroscedastic BO with a second GP fitted to the squared
        GP residuals at the augmented inputs.  Adapted to our unknown-$w$
        setting as follows: the first GP fits $\mu_f(x)\coloneqq \E[f(x,W)]$ on
        $(x_t,y_t)$ pairs; the second GP targets the squared
        residuals $(y_t - \mu_f(x_t))^2$ to obtain the noise-proxy
        $\mathrm{Var}(x) = \E[ (f(x,W)-\mu_f(x))^2 ]$ as a function of $x$ alone, by
        marginalizing out the unknown $w_t$.  RAHBO uses the acquisition
        $x_t \in \arg\max_{x\in\mathcal X} \mathrm{ucb}_t^f(x) - \alpha\,\mathrm{lcb}_t^{\mathrm{var}}(x)$,
        balancing return against the posterior variance of the noise. 
  \item \emph{Random}. Uniform random sampling over $\Xcal$.
\end{itemize}
All baselines share the same initial design ($n_{\rm init}=3$), the same $50$-point candidate
grid in $\Xcal$ and $20$ points for $W$, and the same common-random-
number evaluation sample.

\subsection{Synthetic Instances}\label{exp:synth}

We consider three synthetic benchmarks whose $x$-$w$ coupling makes the
OCE optimum potentially depend on the covariate distribution. The density function of $\ProbStar_W$ is set to be the product of one-dimensional density function $p_w(w_i)$. The one-dimensional density is the truncated
normal rescaled to an interval $[\underline{w},\bar{w}]$, given by
$p_w(w_i) = \phi(\Phi^{-1}(w_i))/(\Phi(\bar{w})-\Phi(\underline{w}))$ for $w_i\in[\underline{w},\bar{w}]$, where
$\phi$ and $\Phi$ are the standard normal probability density function and cumulative distribution function.

The three test functions are:
\begin{align*}
  \mathrm{{sinejoint}}(x,w) &= \sin(2\pi\, x\, w),\qquad
    \Xcal=[0,1],\;\; w\in[0.4, 1.0];\\
  \mathrm{{branin}}(x,w)   &= -\bigl[\,b(x) + 0.6\,(w_1-w_2)\bigr]/17.7,\quad
    \Xcal=[-5,10]\times[0,15],\;\; w\in[0,1]^2;\\
  \mathrm{{sixhump}}(x,w)  &= -h(x_1 + c\,w_1,\; x_2 + c\,w_2),\quad
    \Xcal=[-3,3]\times[-2,2],\;\; w\in[0,1]^2,
\end{align*}
where $c=0.5$, $b(x)=\bigl(-1.275 x_1^2/\pi^2 + 5 x_1/\pi + x_2 - 6\bigr)^2
+ \bigl(10\,(1-1/(8\pi))\cos x_1+10\bigr)^2$ is the classical Branin
function with slight modification, and $h(z_1,z_2)=(4-2.1 z_1^2+z_1^4/3)z_1^2 + z_1 z_2 + (-4+4
z_2^2)z_2^2$ is the classical six-hump camel.  The additive coupling
$(x+ c w)$ in $\mathrm{sixhump}$ (with $c=0.5$) shifts the location of the
optima by up to $\pm 0.5$ in each coordinate, which moves the global
optimum across the six-hump camel's features and makes the choice of
$x$ genuinely sensitive to the distribution of $w$. The $\mathrm{branin}$
benchmark uses a weak additive coupling, which can essentially be treated as additive noise.
The $\mathrm{sinejoint}$
benchmark uses a multiplicative coupling: the mean-optimal $x^*$
maximizes $\E_W[\sin(2\pi x W)]$, while the $\CVaR_{\alpha=0.2}$-optimal
$x^*$ shifts towards smaller value to avoid the tail where $\sin$
becomes negative.  

Tab.~\ref{tab:synth_cumreg} reports the cumulative regret
$R_T=\sum_{t=1}^T (\OCE^u(f(x^\star, W))-\OCE^u(f(x_t, W)))$ at
$T=25$.  RSBO is the clear winner on both \emph{sinejoint} (under
every OCE; a factor of $\sim 2\times$ on CVaR and entropic) and
\emph{sixhump} (a $27.7\times$ advantage on the mean OCE and
$12.6\times$ on CVaR).  On $\mathrm{branin}$ all three methods
roughly tie because the random covariate is weakly
coupled with $x$ via addition.

\begin{table}[h]
\centering
\caption{Cumulative regret $R_T=\sum_{t=1}^T r_t$ at $T=25$ (5 seeds,
$\pm 95\%$ confidence interval) on the synthetic benchmarks.  \textbf{Bold} = best.}
\label{tab:synth_cumreg}
\small
\begin{tabular}{l l c c c c}
\toprule
\textbf{function} & \textbf{OCE} & \textbf{RSBO} & \textbf{GP-UCB} & \textbf{RAHBO} & \textbf{Random}\\
\midrule
sinejoint & mean          & $\mathbf{ 2.4 \pm 1.3}$ & $ 3.8 \pm 1.6$ & $ 4.7 \pm 2.9$ & $15.5 \pm 1.7$\\
          & CVaR$(\alpha{=}0.2)$ & $\mathbf{ 4.7 \pm 2.3}$ & $ 9.3 \pm 3.9$ & $11.4 \pm 6.6$ & $24.2 \pm 1.8$\\
          & entropic       & $\mathbf{ 3.8 \pm 2.3}$ & $ 6.9 \pm 3.0$ & $ 8.9 \pm 5.5$ & $21.7 \pm 1.9$\\
\midrule
branin & mean              & $33.3 \pm 10.5$ & $\mathbf{29.2 \pm 15.1}$ & $37.6 \pm 5.5$ & $84.8 \pm 7.1$\\
       & CVaR$(\alpha{=}0.2)$ & $36.5 \pm 12.0$ & $\mathbf{29.2 \pm 15.1}$ & $37.6 \pm 5.5$ & $84.8 \pm 7.1$\\
       & entropic           & $33.3 \pm 10.5$ & $\mathbf{29.2 \pm 15.1}$ & $37.6 \pm 5.5$ & $84.8 \pm 7.1$\\
\midrule
sixhump & mean             & $\mathbf{ 88.7 \pm 65.6}$ & $2460 \pm 68$ & $ 395 \pm 514$ & $ 695 \pm 247$\\
        & CVaR$(\alpha{=}0.2)$ & $\mathbf{282.7 \pm 231.3}$ & $3556 \pm 102$ & $ 583 \pm 746$ & $1042 \pm 368$\\
        & entropic          & $\mathbf{256.0 \pm 283.6}$ & $4036 \pm 112$ & $ 666 \pm 859$ & $1195 \pm 417$\\
\bottomrule
\end{tabular}
\end{table}

\begin{figure}[h]
\centering
\begin{minipage}{.5\linewidth}
\centering
\includegraphics[width=\linewidth]{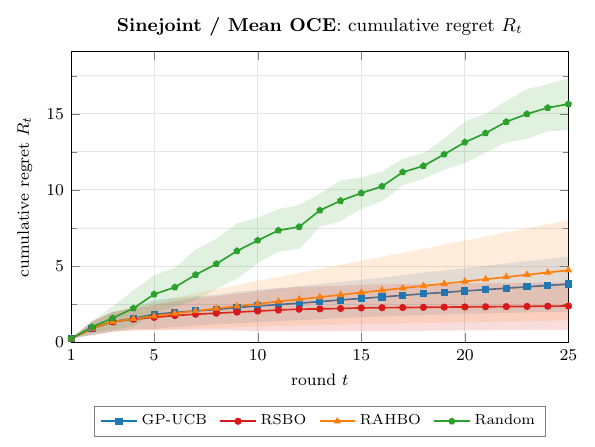}
\vspace{-4pt}\textbf{(a)} Mean OCE
\end{minipage}\hfill
\begin{minipage}{.5\linewidth}
\centering
\includegraphics[width=\linewidth]{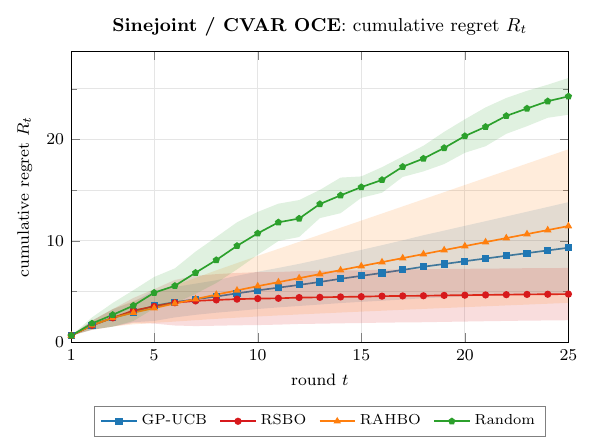}
\vspace{-4pt}\textbf{(b)} CVaR$(\alpha{=}0.2)$ OCE
\end{minipage}
\caption{Cumulative regret $R_t$ on the \emph{sinejoint} benchmark.
RSBO's risk-aware acquisition exploits the lower-tail information
and converges to $R_t\approx 5$ in the CVaR case, while GP-UCB,
RAHBO, and Random remain $\sim 2$--$5\times$ worse.}
\label{fig:sinejoint}
\end{figure}

Fig.~\ref{fig:sinejoint} shows the per-round cumulative-regret
trajectories for representative OCEs. It highlights the superior performance of our algorithm again.


\subsection{Financial Portfolio Management}\label{exp:portfolio}

We introduce a 2-D portfolio benchmark where the mean- and CVaR-optimal decisions are distinct.  The decision $x\in[0,1]^2$ is the allocation to
two assets; the covariate $w\in[0,1]^2$ shifts the expected return of
each asset.  Asset $1$ has a fat-tailed, $w_2$-driven noise
$\sigma_1(w_2) = 0.05 + 0.5\,w_2$, while Asset $2$ is homoscedastic
with $\sigma_2 = 0.05$.  The forward model is a {deterministic}
function of $(x,w)$:
\begin{align*}
r_1(w) &= \mu_1 + \delta\,(w_1-0.5) + \sigma_1(w_2)\,z_1(w),\\
r_2(w) &= \mu_2 + \delta\,(w_2-0.5) + \sigma_2\,z_2(w),\\
f(x,w) &= x_1\,r_1(w) + x_2\,r_2(w),
\end{align*}
with $\mu = (0.5, 0.4)$, $\delta = 0.2$, and where
$z(w) = (z_1(w), z_2(w))$ is a fixed deterministic map
(Box--Muller transform: $z_1(w) = \sqrt{-2\log u(w_1)}\,
\cos 2\pi v(w_2)$, $z_2(w) = \sqrt{-2\log u(w_1)}\,
\sin 2\pi v(w_2)$ with $u = \operatorname{frac}(3141\,w_1)$ and
$v = \operatorname{frac}(2718\,w_2)$,
where $\operatorname{frac}(x)=x-\lfloor x\rfloor$ denotes the fractional
part).  $w_1,w_2$ are independently drawn from Uniform$[0,1]$.
The BO algorithm receives noisy evaluations $y_t = f(x_t,w_t) + \xi_t$
with $\xi_t\sim\Ncal(0,\sigma^2_{\rm obs})$, $\sigma_{\rm obs}=0.05$.

\begin{figure}[h]
\centering
\includegraphics[width=0.5\textwidth]{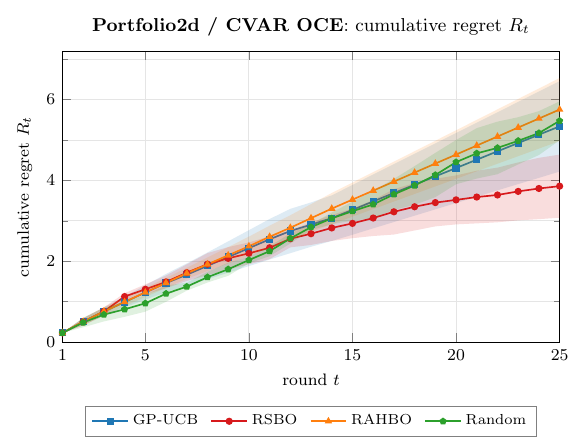}
\caption{Cumulative regret $R_t$ on the \emph{Portfolio}
benchmark (CVaR$(\alpha=0.2)$ OCE). }
\label{fig:portfolio2d_cumreg}
\end{figure}

Fig.~\ref{fig:portfolio2d_cumreg} shows the per-round cumulative
regret under the CVaR$(\alpha=0.2)$ OCE. RSBO's risk-aware acquisition
keeps it ahead of GP-UCB and RAHBO throughout the run, validating
that the empirical-OCE plug-in correctly exploits the lower-tail
information that the risk-neutral baselines discard.

Tab.~\ref{tab:portfolio2d} reports both cumulative regret $R_T$ and
the final simple regret $r_T$ (the best recommendation so far) at
$T{=}25$.
Under the CVaR OCE, RSBO achieves $R_T = 3.86 \pm 0.68$ (vs.\
$5.34 \pm 0.98$ for GP-UCB and $5.75 \pm 0.68$ for RAHBO), and
simple regret $r_T = 0.02 \pm 0.03$ (vs.\ $0.11 \pm 0.06$ and
$0.20 \pm 0.03$).  Under the entropic OCE, RSBO's simple regret
is $0.08 \pm 0.07$ vs.\ $0.12 \pm 0.05$ (GP-UCB) and
$0.19 \pm 0.03$ (RAHBO).
Under the mean OCE, GP-UCB's simple regret ($0.19 \pm 0.11$) is
slightly lower than RSBO's ($0.28 \pm 0.10$), consistent with the
expectation that the risk-neutral baseline is competitive when the
risk metric is the mean.  Overall the portfolio results validate
that the empirical-OCE plug-in correctly exploits lower-tail
information and outperforms risk-neutral/specific baselines when the OCE is genuinely risk-sensitive, without
sacrificing performance on the mean.

\begin{table}[h]
\centering
\caption{Portfolio: cumulative regret $R_T$ (top) and final
simple regret $r_T$ (bottom) at $T{=}25$ (5 seeds, $\pm 95\%$ confidence interval).
RSBO achieves the lowest $R_T$ and $r_T$ under the CVaR/entropic OCE.  \textbf{Bold} = best.}
\label{tab:portfolio2d}
\small
\begin{tabular}{l c c c c}
\toprule
\textbf{OCE / metric} & \textbf{RSBO} & \textbf{GP-UCB} & \textbf{RAHBO} & \textbf{Random}\\
\midrule
mean / $R_T$                 & $ 9.80 \pm 1.77$ & $\mathbf{ 9.19 \pm 1.96}$ & $10.40 \pm 1.45$ & $10.60 \pm 0.67$ \\
CVaR$(\alpha{=}0.2)$ / $R_T$ & $\mathbf{ 3.86 \pm 0.68}$ & $ 5.34 \pm 0.98$ & $ 5.75 \pm 0.68$ & $ 5.47 \pm 0.48$ \\
entropic$(\beta{=}{-5})$ / $R_T$ & $\mathbf{ 5.54 \pm 2.45}$ & $ 5.69 \pm 1.47$ & $ 6.01 \pm 1.16$ & $ 5.96 \pm 0.48$ \\
\midrule
mean / $r_T$                 & $0.28 \pm 0.10$ & $\mathbf{0.19 \pm 0.11}$ & $0.37 \pm 0.06$ & $0.19 \pm 0.11$ \\
CVaR$(\alpha{=}0.2)$ / $r_T$ & $\mathbf{0.02 \pm 0.03}$ & $0.11 \pm 0.06$ & $0.20 \pm 0.03$ & $0.13 \pm 0.10$ \\
entropic$(\beta{=}{-5})$ / $r_T$ & $\mathbf{0.08 \pm 0.07}$ & $0.12 \pm 0.05$ & $0.19 \pm 0.03$ & $0.15 \pm 0.10$ \\
\bottomrule
\end{tabular}
\end{table}

\subsection{Computational Cost}\label{exp:wallclock}

Tab.~\ref{tab:wallclock} reports the per-run wall-clock time of each
algorithm on the synthetic and portfolio benchmarks.
\begin{table}[h]
\centering
\caption{Per-run wall-clock time (mean over all runs across the
synthetic and portfolio benchmarks).  Times measured on a single
CPU thread.}
\label{tab:wallclock}
\small
\begin{tabular}{l c c}
\toprule
\textbf{Algorithm} & \textbf{Mean (s)} & \textbf{Relative to RSBO}\\
\midrule
Random       & $\mathbf{0.01}$ & $0.001\times$ \\
GP-UCB       & $4.75$ & $0.69\times$ \\
RAHBO        & $6.42$ & $0.94\times$ \\
RSBO         & $6.85$ & $1.00\times$ \\
\bottomrule
\end{tabular}
\end{table}

All four practical algorithms finish within $\sim 7$ seconds on
average; GP-UCB is the fastest at $4.75\,\mathrm{s}$ because it fits a
smaller x-only GP, while RSBO
carries the additional cost of fitting the full $(x,w)$-space GP and the
risk-sensitive acquisition. This set of comparisons highlight the computational feasibility of our algorithm.

\section{Conclusion}
\label{sec:conclusion}

We developed a Bayesian optimization framework for risk-sensitive
objectives under an unknown and uncontrollable covariate distribution.
By formulating the objective through optimized certainty equivalents
(OCEs), our method accommodates a broad class of risk preferences within
a single algorithmic framework. The key idea is to combine an RKHS
surrogate for the black-box function with an empirical-OCE estimator
based on the covariate samples observed online.

We established a high-probability regret bound that explicitly separates
the cost of learning the black-box function from the cost of estimating
the unknown covariate distribution. The former is characterized by the
kernel's information gain; the latter is controlled by a uniform
empirical-OCE concentration bound. This decomposition yields sublinear
regret rates for common kernels and clarifies the statistical price of
optimizing a risk-sensitive objective under an unknown distribution.
Our experiments confirm that the framework effectively handles different
risk criteria and is competitive with both risk-neutral and risk-specific
BO baselines.

An important direction for future work is to extend the framework to
non-stationary or dependent distributions, where the
empirical distribution must be replaced by an estimator that accounts for
temporal variation or dependence.


\newpage
\appendix
\section{Proof of Lemma~\ref{lem:common_kernel_lipschitz}(Uniform Lipschitz kernel)}
\begin{proof}
For the linear kernel $k(z,z')=z^\top z'$, the canonical feature map is
$\phi(z)=z$, so, with $z=(x,w)$ and $z'=(x',w)$,
$\|k(z, \cdot)-k(z',\cdot)\|_{\mathcal{H}}=\|\phi(z)-\phi(z')\|_2=\|x-x'\|$, giving $L_k=1$. 

For the squared-exponential kernel with length scale $\ell_x$ in the
$x$-coordinates, the reproducing-kernel identity gives
\[
\begin{aligned}
\|k((x,w),\cdot)-k((x',w),\cdot)\|_{\Hil}^2
&=k((x,w),(x,w))+k((x',w),(x',w))\\
&\quad-2k((x,w),(x',w))\\
&=2\left(1-\exp\left(-\frac{\|x-x'\|^2}{2\ell_x^2}\right)\right)\\
&\le\frac{\|x-x'\|^2}{\ell_x^2},
\end{aligned}
\]
where the inequality follows by $1-e^{-a}\le a,\forall a\in\mathbb R$. Hence $L_k=1/\ell_x$.

For a Mat\'ern kernel with smoothness $\nu>1$, write the kernel in the
usual stationary form $k(z,z')=\kappa(r)$, where $r=\|z-z'\|$ and
$\kappa:[0,\infty)\to\mathbb R$ is the Mat\'ern covariance profile. For $z=(x,w)$ and $z'=(x',w)$, the reproducing-kernel
identity gives
\[
\|k(z,\cdot)-k(z',\cdot)\|_{\Hil}^2
=2\bigl[\kappa(0)-\kappa(r)\bigr],
\qquad r=\|x-x'\|.
\]
For $\nu>1$, the Mat\'ern profile is differentiable at the origin with
$\kappa'(0)=0$, and its local expansion therefore satisfies
$\kappa(0)-\kappa(r)=O(r^2)$ as $r\downarrow0$. Hence
$[2(\kappa(0)-\kappa(r))]^{1/2}/r$ has a finite limit at the origin.
Away from zero this ratio is continuous, and compactness of $\mathcal X$
means that $r$ ranges over a compact interval. The ratio is therefore bounded
on the entire admissible range, yielding a finite constant $L_k$.

\end{proof}

\section{Proof of Theorem~\ref{thm:sncs} (Self-normalized confidence set)}
\label{app:sncs-thm}

\paragraph{Proof roadmap.}
The proof can be decomposed into four steps. First, conditional sub-Gaussianity
produces an exponential supermartingale for every fixed RKHS direction. Second,
a Gaussian mixture converts the collection of directional inequalities into a
bound on the full self-normalized noise vector. Third, a determinant identity
turns the resulting normalization into the usual kernel information-gain
quantity. Finally, the regularized least-squares normal equation transfers the
noise bound to the estimation error. The detailed proof is shown below.


We write
\[
    z_s\coloneqq(x_s,w_s),\qquad
    \phi_s\coloneqq\phi(z_s)=k(z_s,\cdot),\qquad
    y_s=f(z_s)+\xi_s,
    \quad s=1,\ldots,t-1.
\]
Define
\[
    A_t:=\sum_{s=1}^{t-1}\phi_s\otimes\phi_s,
    \qquad
    V_t:=\eta I_{\Hil}+A_t,
    \qquad
    S_t:=\sum_{s=1}^{t-1}\xi_s\phi_s.
\]
We use the norm
$\|h\|_{V_t}^2:=\langle h,V_t h\rangle_{\Hil}$ and its dual
$\|g\|_{V_t^{-1}}^2:=\langle g,V_t^{-1}g\rangle_{\Hil}$.

\paragraph{Step 1: a conditional exponential supermartingale.}
Let
\[
    \mathcal G_s=\sigma(\mathcal F_{s-1},x_s,w_s)
\]
be the sigma-field with respect to which $\xi_s$ is conditionally
sub-Gaussian. For every fixed $h\in\Hil$, define
\[
    M_t(h):=
    \exp\!\left(
        \frac{1}{R}\sum_{s=1}^{t-1}\xi_s\langle h,\phi_s\rangle_{\Hil}
        -\frac12\sum_{s=1}^{t-1}\langle h,\phi_s\rangle_{\Hil}^2
    \right).
\]
The conditional sub-Gaussian assumption implies
\[
\begin{aligned}
\E\!\left[\exp\!\left(
    \frac{\xi_s}{R}\langle h,\phi_s\rangle
    -\frac{1}{2}\langle h,\phi_s\rangle^2
\right)\middle|\mathcal G_s\right]
&\le 1.
\end{aligned}
\]
Indeed, apply the assumed inequality with
$\theta=\langle h,\phi_s\rangle/R$. Since $\phi_s$ is measurable with
respect to $\mathcal G_s$, the coefficient multiplying $\xi_s$ is
fixed under this conditional expectation. Consequently, iterated
conditional expectation shows that $M_t(h)$ is a nonnegative
supermartingale.

This argument is valid even though $w_s$ is not known at time $s-1$.
We condition on $w_s$ before applying the noise inequality; no predictability
of $w_s$ is required.

\paragraph{Step 2: Gaussian mixture.}
Let $r_t=\dim(\mathcal{S}_t)$, where
$\mathcal{S}_t=\operatorname{span}\{\phi_1,\ldots,\phi_{t-1}\}$.
Consider the Gaussian prior on $\mathcal{S}_t$
\[
h\sim\mathcal{N}(0,\eta^{-1}I_{\mathcal{S}_t}),
\]
whose density with respect to Lebesgue measure on $\mathcal{S}_t$ is
\[
p_t(h)
\propto
\exp\left(-\frac{\eta}{2}\|h\|_{\mathcal{H}}^2\right).
\]
Define the Gaussian mixture
\[
\overline{M}_t
=
\int_{\mathcal{S}_t} M_t(h)p_t(h)\,dh.
\]
Using the definition of $M_t(h)$ from Step 1, we obtain
\begin{align*}
\overline{M}_t
&\propto
\int_{\mathcal{S}_t}
\exp\left(
\frac{1}{R}\langle h,S_t\rangle_{\mathcal{H}}
-\frac12\langle h,A_t h\rangle_{\mathcal{H}}
-\frac{\eta}{2}\|h\|_{\mathcal{H}}^2
\right)dh\\
&=
\int_{\mathcal{S}_t}
\exp\left(
-\frac12\langle h,V_t h\rangle_{\mathcal{H}}
+\frac{1}{R}\langle h,S_t\rangle_{\mathcal{H}}
\right)dh,
\end{align*}
where $V_t=\eta I+A_t$.

Completing the square gives
\begin{align*}
&-\frac12\langle h,V_t h\rangle_{\mathcal{H}}
+\frac{1}{R}\langle h,S_t\rangle_{\mathcal{H}}\\
&\quad=
-\frac12
\left\langle
h-\frac{1}{R}V_t^{-1}S_t,\,
V_t\left(h-\frac{1}{R}V_t^{-1}S_t\right)
\right\rangle_{\mathcal{H}}
+\frac{1}{2R^2}\|S_t\|_{V_t^{-1}}^2,
\end{align*}
where
$\|S_t\|_{V_t^{-1}}^2
=\langle S_t,V_t^{-1}S_t\rangle_{\mathcal{H}}$.
Evaluating the Gaussian integral therefore yields
\begin{equation}
\overline{M}_t
=
\left(
\frac{\det(\eta I_{\mathcal{S}_t})}
{\det(V_t|_{\mathcal{S}_t})}
\right)^{1/2}
\exp\left(
\frac{1}{2R^2}\|S_t\|_{V_t^{-1}}^2
\right).
\label{eq:gaussian-mixture-detailed}
\end{equation}

\paragraph{Step 3: convert the determinant term to information gain.}
Let $\Phi_{t-1}:\mathbb R^{t-1}\to\Hil$ be the linear operator whose columns are
$\phi_1,\ldots,\phi_{t-1}$. Then
\[
    A_t=\Phi_{t-1}\Phi_{t-1}^*,
    \qquad
    K_{t-1}=\Phi_{t-1}^*\Phi_{t-1},
\]
where $K_{t-1}=[k(z_i,z_j)]_{i,j\le t-1}$. The nonzero eigenvalues of
$\Phi_{t-1}\Phi_{t-1}^*$ and $\Phi_{t-1}^*\Phi_{t-1}$ coincide. Therefore the finite-dimensional
determinant identity gives
\[
\begin{aligned}
    \frac{\det(V_t|_{\mathcal S_t})}
         {\det(\eta I_{\mathcal S_t})}
    &=\det\!\left(I_{\mathcal S_t}+\eta^{-1}A_t\right)\\
    &=\det\!\left(I_{t-1}+\eta^{-1}K_{t-1}\right).
\end{aligned}
\]
By definition,
\[
    \gamma_t
    :=\frac12\log\det\!\left(I_{t-1}+\eta^{-1}K_{t-1}\right).
\]
Thus \eqref{eq:gaussian-mixture-detailed} becomes
\[
    \overline M_t
    =\exp\!\left(
       \frac{\|S_t\|_{V_t^{-1}}^2}{2R^2}
       -\gamma_t
    \right).
\]
Since the conditional expectation of $\overline M_t$ is at most one (since $M_t(h)$ is a supermartingale as shown in Step 1),
Markov's inequality applies directly to the nonnegative random variable
$\overline M_t$:
$\Prob(\overline M_t \ge \delta_t^{-1} \mid \mathcal I_t) \le \delta_t\,\E[\overline M_t \mid \mathcal I_t] \le \delta_t$.
Solving $\overline M_t \ge \delta_t^{-1}$ for $\|S_t\|_{V_t^{-1}}$
using~\eqref{eq:gaussian-mixture-detailed} yields the concentration
bound, conditionally on the input sequence,
\[
    \Prob\!\left(
       \|S_t\|_{V_t^{-1}}^2
       >2R^2\left(\gamma_t+\log\frac1{\delta_t}\right)
       \middle|\mathcal I_t
    \right)\le\delta_t.
\]
The same bound holds unconditionally after integrating over $\mathcal I_t$.
Because $\sum_t\delta_t\le\delta$, a union bound gives, with
probability at least $1-\delta$, simultaneously for all $t$.
\begin{equation}
\label{eq:noise-self-normalized}
    \|S_t\|_{V_t^{-1}}
    \le
    R\sqrt{2\left(\gamma_t+\log\frac1{\delta_t}\right)}.
\end{equation}

\paragraph{Step 4: relate the noise vector to the estimation error.}
The first-order optimality condition for the regularized least-squares
problem is
\[
    \sum_{s=1}^{t-1}(y_s-\hat f_t(z_s))\phi_s
    =\eta\hat f_t.
\]
Equivalently,
\[
    V_t\hat f_t=\sum_{s=1}^{t-1} y_s\phi_s.
\]
Using $y_s=f(z_s)+\xi_s$ gives
\[
\begin{aligned}
V_t\hat f_t
&=\sum_{s=1}^{t-1}
   \left(\langle f,\phi_s\rangle+\xi_s\right)\phi_s\\
&=A_tf+S_t\\
&=(V_t-\eta I)f+S_t.
\end{aligned}
\]
Therefore
\begin{equation}
\label{eq:error-normal-equation}
    V_t(\hat f_t-f)=S_t-\eta f.
\end{equation}
Multiplying by $V_t^{-1/2}$ and taking the Hilbert-space norm,
\[
    \|\hat f_t-f\|_{V_t}
    \le
    \|S_t\|_{V_t^{-1}}
    +\eta\|f\|_{V_t^{-1}}.
\]
Since $V_t\succeq\eta I$, we have
$V_t^{-1}\preceq\eta^{-1}I$, and hence
\[
    \eta\|f\|_{V_t^{-1}}
    \le
    \sqrt\eta\|f\|_{\Hil}
    \le B\sqrt\eta.
\]
Combining this inequality with \eqref{eq:noise-self-normalized} gives
\[
    \|\hat f_t-f\|_{V_t}
    \le
    B\sqrt\eta
    +R\sqrt{2\left(\gamma_t+\log\frac1{\delta_t}\right)}
    =\beta_t.
\]
This proves Theorem~\ref{thm:sncs}.

\section{Proof of Lemma~\ref{lem:sncs-pw} (Pointwise confidence)}
\label{app:sncs-lem}

Fix $z\in\mathcal X\times\mathcal W$. By the reproducing property,
\[
    f(z)-\hat f_t(z)
    =\inner{f-\hat f_t}{\phi(z)}.
\]
Insert $V_t^{1/2}V_t^{-1/2}$:
\[
\begin{aligned}
    f(z)-\hat f_t(z)
    & =
    \inner{V_t^{1/2}(f-\hat f_t)}
          {V_t^{-1/2}\phi(z)}.
\end{aligned}
\]
Cauchy--Schwarz in $\Hil$ yields
\[
\begin{aligned}
    |f(z)-\hat f_t(z)|
    &\le
    \|V_t^{1/2}(f-\hat f_t)\|_{\Hil}
    \|V_t^{-1/2}\phi(z)\|_{\Hil}\\
    &=
    \|f-\hat f_t\|_{V_t}
    \sqrt{\inner{\phi(z)}{V_t^{-1}\phi(z)}}.
\end{aligned}
\]
On the confidence event from
Theorem~\ref{thm:sncs}, the first factor is at most $\beta_t$.
Finally, the kernel-matrix representation of the inverse covariance operator follows from the Woodbury matrix identity: $(\eta I + \Phi_t\Phi_t^\top)^{-1} = \eta^{-1}[I - \Phi_t(K_{t-1}+\eta I)^{-1}\Phi_t^\top]$, where $\Phi_t$ stacks the feature mappings.  Applying this to the inner product gives
\[
    \inner{\phi(z)}{V_t^{-1}\phi(z)}
    =\eta^{-1}\left[k(z,z)-k_{t-1}(z)^\top
    (K_{t-1}+\eta I)^{-1}k_{t-1}(z)\right].
\]
The bracketed term is exactly $\sigma_t^2(z)$.
This establishes the lemma.

\section{Numerical stability and singular Gram matrices}
\label{app:numerical-stability}

The main text presents the finite-dimensional inner problem under the simplified
assumption that the relevant matrices are positive definite. This appendix
records the corresponding numerically stable implementation when a matrix is
singular or poorly conditioned.

\paragraph{Historical kernel matrix.}
The matrix $K_{t-1}+\eta I_{t-1}$ is positive definite for $\eta>0$. We therefore
recommend computing a Cholesky factorization
$K_{t-1}+\eta I_{t-1}=R_tR_t^\top$ and solving linear systems by triangular
substitution rather than explicitly forming the inverse.

\paragraph{Singular or ill-conditioned $\Sigma_t(x)$.}
Let
$\Sigma_t(x)=U\operatorname{diag}(\rho_1,\ldots,\rho_n)U^\top$
be an eigendecomposition with eigenvalues ordered decreasingly. Retain the
$r$ eigenvalues satisfying $\rho_i>\tau_{\rm svd}$ ($\tau_{\rm svd}$ is a numerical stability parameter) and write
$U_r=[u_1,\ldots,u_r]$. The confidence ellipsoid is then represented by
\[
g=\mu_t(x)+\beta_t U_r\operatorname{diag}(\sqrt{\rho_1},\ldots,\sqrt{\rho_r})v,
\qquad \|v\|_2\le1.
\]
Equivalently, one may use $\Sigma_t(x)^\dagger$ together with the range
condition $g-\mu_t(x)\in\operatorname{range}(\Sigma_t(x))$.

\paragraph{Singular or ill-conditioned $K_{x,t}$.}
Use the eigendecomposition or SVD
$K_{x,t}=U_K\operatorname{diag}(\kappa_1,\ldots,\kappa_n)U_K^\top$.
The minimum RKHS interpolation norm is
$g^\top K_{x,t}^\dagger g$, provided
$g\in\operatorname{range}(K_{x,t})$. Hence the RKHS-ball screening
constraint is implemented as
\[
g^\top K_{x,t}^\dagger g\le B^2,
\qquad g\in\operatorname{range}(K_{x,t}).
\]
In an SVD implementation this is enforced by parameterizing $g$ only in the
retained left-singular-vector subspace.




\section{Proof of Lemma~\ref{lem:utility_reg}}
\begin{proof}
We verify concavity, the required tail-slope conditions, and Lipschitz
continuity on the compact interval needed by the analysis.

\paragraph{Mean.}
For $u(r)=r$, the function is affine and hence concave, with derivative
$u'(r)=1$ everywhere. Thus both tail conditions hold with equality, and
$L_u=1$.

\paragraph{Entropic risk.}
For $\beta<0$,
\[
    u_\beta(r)=\frac{1}{\beta}e^{\beta t}-\frac1\beta,
    \qquad
    u_\beta'(r)=e^{\beta t}>0,
    \qquad
    u_\beta''(r)=\beta e^{\beta t}<0.
\]
Thus $u_\beta$ is concave. Moreover, because $\beta<0$,
$u_\beta'(r)\ge1$ for $t\le0$ and $u_\beta'(r)\le1$ for $t\ge0$.
Hence the two tail-slope conditions hold with $z_-=z_+=0$.
On any compact interval $\mathcal I$, $u_\beta'$ is continuous and therefore
bounded, so the mean-value theorem gives
\[
    |u_\beta(\lambda_1)-u_\beta(\lambda_2)|
    \le \sup_{\lambda\in \mathcal I}|u_\beta'(\lambda)|\,|\lambda_1-\lambda_2|.
\]
Thus $u_\beta$ is Lipschitz on the interval used in the theorem.

\paragraph{CVaR.}
For $\alpha\in(0,1]$,
\[
    u_\alpha(r)=-\frac1\alpha[-t]_+.
\]
Equivalently,
\[
    u_\alpha(r)=
    \begin{cases}
       t/\alpha,&t<0,\\
       0,&t\ge0.
    \end{cases}
\]
This is piecewise affine with nonincreasing slope from $1/\alpha$ to $0$,
so it is concave. The left derivative is $1/\alpha\ge1$ and the right
slope is $0\le1$, giving the required tail conditions with $z_-=z_+=0$.
Finally, since the positive-part map is $1$-Lipschitz,
\[
    |u_\alpha(t_1)-u_\alpha(t_2)|
    \le \frac1\alpha|t_1-t_2|.
\]
Thus one may take $L_u=1/\alpha$.

\paragraph{Mean--variance OCE.}
For the utility in Table~\ref{tab:pop_oce},
\[
    u_c(r)=
    \begin{cases}
      t-ct^2,&t\le1/(2c),\\
      1/(4c),&t>1/(2c).
    \end{cases}
\]
For $t<1/(2c)$,
\[
    u_c'(r)=1-2ct,\qquad u_c''(r)=-2c<0,
\]
whereas for $t>1/(2c)$ the derivative is zero. The two one-sided
derivatives agree at $t=1/(2c)$, so $u_c$ is continuously differentiable
and concave. For $t\le0$, $u_c'(r)\ge1$, while for $t\ge1/(2c)$,
$u_c'(r)=0$. Thus the required tail conditions hold with
$z_-=0$ and $z_+=1/(2c)$. Since $u_c'$ is continuous on every compact
interval, it is bounded there, and the mean-value theorem establishes the
required Lipschitz property.
\end{proof}

\section{Proof of Lemma~\ref{lem:oce_conf} (Uniform Approximation).}
\label{app:oce-conf}

Let $n:=t-1$ and
\[
\Gamma:=[\lambda_{\rm lb},\lambda_{\rm ub}],
\qquad
\Delta_\lambda:=\lambda_{\rm ub}-\lambda_{\rm lb}.
\]
At round $t$, the empirical distribution is based only on the $n=t-1$
previous environmental observations,
$\hat{\Prob}_t=n^{-1}\sum_{s=1}^{n}\delta_{w_s}$, where $\delta_{w_s}$ is the Dirac measure at the point $w_s$. In this proof, we also use $\Prob^\star$ to denote the ground-truth distribution of the environmental variable $W$. We first establish a
uniform bound for the empirical average of the utility and then extend it
uniformly over $x$ and $\tilde f$ by covering arguments.

\paragraph{Step 1: restriction of the OCE auxiliary variable.}
For every $\tilde f\in\mathcal B_f$ and every distribution supported on
$\mathcal W$, the RKHS reproducing property and $k\le1$ give
$|\tilde f(x,w)|\le B$.  By Assumption~\ref{assum:grad}, the slopes of $u$
are at least one to the left of $z_-$ and at most one to the right of
$z_+$.  The same argument as in the proof of Lemma~\ref{lem:utility_reg}
therefore shows that
\[
\sup_{\lambda\in\mathbb R}
\left\{\lambda+\E[u(\tilde f(x,W)-\lambda)]\right\}
=
\max_{\lambda\in\Gamma}
\left\{\lambda+\E[u(\tilde f(x,W)-\lambda)]\right\}.
\]
Consequently, for any $x$ and $\tilde f$,
\begin{equation}
\left|
\operatorname{OCE}^u(\tilde f(x,W_{\hat{\Prob}_t}))
-\operatorname{OCE}^u(\tilde f(x,W_{\Prob^\star}))
\right|\le
\sup_{\lambda\in\Gamma}
\left|
\E_{\hat{\Prob}_t}[u(\tilde f(x,W)-\lambda)]
-\E_{\Prob^\star}[u(\tilde f(x,W)-\lambda)]
\right|.
\label{eq:oce-reduction-app}
\end{equation}

\paragraph{Step 2: concentration for a fixed $(\tilde f,x,\lambda)$.}
Fix $\tilde f\in\mathcal B_f$, $x\in\mathcal X$, and $\lambda\in\Gamma$ and define
\[
Y_s:=u(\tilde f(x,w_s)-\lambda),
\qquad s=1,\ldots,n.
\]
By Assumptions~\ref{assum:basic}--\ref{assum:covar}, the variables
$Y_s$ are i.i.d. and bounded in absolute value by $C_u$.  Hence Hoeffding's
inequality gives, for any $\eta>0$,
\[
\Prob\left(
\left|
\frac1n\sum_{s=1}^{n}Y_s-\E_{\Prob^\star}Y_1
\right|>\eta
\right)
\le 2\exp\left(-\frac{n\eta^2}{2C_u^2}\right).
\]
Thus, with probability at least $1-\delta'$, the deviation is at most
\[
C_u\sqrt{\frac{2\log(2/\delta')}{n}}.
\label{eq:fixed-oce-app}
\]

\paragraph{Step 3: uniformity over $\lambda$.}
Let $\Gamma_{1/t}$ be a $1/t$-net of $\Gamma$.  We may choose it so that
\[
|\Gamma_{1/t}|\le 1+\Delta_\lambda t.
\]
Apply \eqref{eq:fixed-oce-app} to every point of this finite net with
failure probability $\delta'/|\Gamma_{1/t}|$ and take a union bound.  Since
$u$ is $L_u$-Lipschitz on the relevant interval, for every
$\lambda\in\Gamma$ there exists $\lambda_j\in\Gamma_{1/t}$ with
$|\lambda-\lambda_j|\le t^{-1}$ and hence
\begin{align*}
&\left|
\E_{\hat{\Prob}_t}[u(\tilde f(x,W)-\lambda)]
-\E_{\Prob^\star}[u(\tilde f(x,W)-\lambda)]
\right|\\
\quad\le
&\left|
\E_{\hat{\Prob}_t}[u(\tilde f(x,W)-\lambda_j)]
-\E_{\Prob^\star}[u(\tilde f(x,W)-\lambda_j)]
\right|
+2L_u|\lambda-\lambda_j|.
\end{align*}
Therefore, with probability at least $1-\delta'$,
\begin{equation}
\sup_{\lambda\in\Gamma}
\left|
\E_{\hat{\Prob}_t}[u(\tilde f(x,W)-\lambda)]
-\E_{\Prob^\star}[u(\tilde f(x,W)-\lambda)]
\right|
\le
\frac{2L_u}{t}
+C_u\sqrt{
\frac{2\log\!\left(\frac{2(1+\Delta_\lambda t)}{\delta'}\right)}{t-1}}.
\label{eq:lambda-uniform-app}
\end{equation}

\paragraph{Step 4: uniformity over $x$.}
Let $\mathcal X_{1/t}$ be a $1/t$-cover of $\mathcal X$.  Since
$\mathcal X$ is compact and contained in a $d$-dimensional Euclidean space,
there exists $C_{\mathcal X}$ such that
\[
|\mathcal X_{1/t}|
\le C_{\mathcal X}t^d.
\]
Apply \eqref{eq:lambda-uniform-app} to every point in this cover and take a
union bound.  If $x$ is within $1/t$ of a covering point $x_j$, the kernel
Lipschitz assumption and the reproducing property give, for every $w$,
\begin{align*}
|\tilde f(x,w)-\tilde f(x_j,w)|
&\le B\,
\|k((x,w),\cdot)-k((x_j,w),\cdot)\|_{\mathcal H}\\
&\le B\sqrt{2L_x\|x-x_j\|}
\le B\sqrt{\frac{2L_x}{t}}.
\end{align*}
Consequently, the two expectation terms in \eqref{eq:oce-reduction-app}
change by at most
$L_uB\sqrt{2L_x/t}$ each.  Hence, with probability at least
$1-\delta'$, uniformly over $x\in\mathcal X$,
\begin{align}
\sup_{\lambda\in\Gamma}
\left|
\E_{\hat{\Prob}_t}[u(\tilde f(x,W)-\lambda)]
-\E_{\Prob^\star}[u(\tilde f(x,W)-\lambda)]
\right|
\le{}&
\frac{2L_u}{t}
+2L_uB\sqrt{\frac{2L_x}{t}}
\nonumber\\
&+C_u\sqrt{
\frac{2\log\!\left(
\frac{2C_{\mathcal X}t^d(1+\Delta_\lambda t)}{\delta'}
\right)}{t-1}}.
\label{eq:x-uniform-app}
\end{align}

\paragraph{Step 5: uniformity over the RKHS ball.}
Let $\mathcal F_\epsilon$ be an $\epsilon$-cover of
$\mathcal B_f$ under $\|\cdot\|_\infty$, with cardinality
$\mathcal N(\mathcal B_f,\epsilon,\|\cdot\|_\infty)$.  Apply
\eqref{eq:x-uniform-app} to every $f_j\in\mathcal F_\epsilon$ and take a
union bound.  For any $\tilde f\in\mathcal B_f$, choose $f_j$ with
$\|\tilde f-f_j\|_\infty\le\epsilon$.  Since $u$ is $L_u$-Lipschitz,
for either distribution,
\[
\left|
\E[u(\tilde f(x,W)-\lambda)]
-\E[u(f_j(x,W)-\lambda)]
\right|\le L_u\epsilon.
\]
Thus the difference between the empirical and population expectations
changes by at most $2L_u\epsilon$.  Substituting this bound and the
two-sided Hoeffding inequality \eqref{eq:x-uniform-app} into the total
error decomposition, with probability at least $1-\delta$,
\begin{align}
\sup_{x\in\mathcal X,\,\tilde f\in\mathcal B_f}
&\left|
\operatorname{OCE}^u(\tilde f(x,W_{\hat{\Prob}_t}))
-\operatorname{OCE}^u(\tilde f(x,W_{\Prob^\star}))
\right|
\nonumber\\
\le&
2L_u\epsilon
+\frac{2L_u}{t}
+2L_uB\sqrt{\frac{2L_x}{t}}+C_u\sqrt{
\frac{2\log\!\left[
\frac{2C_{\mathcal X}t^d(1+\Delta_\lambda t)
\mathcal N(\mathcal B_f,\epsilon,\|\cdot\|_\infty)}{\delta}
\right]}{t-1}}.
\label{eq:oce-uniform-final-app}
\end{align}

Finally, set $\epsilon=T^{-1/2}$.  Since $t\le T$ and $t\ge2$, the
non-logarithmic discretization terms can be absorbed into the
$1/\sqrt{t}$ scale.  Using $1+\Delta_\lambda t\le(\Delta_\lambda+2)t$
and the fact that the logarithmic factor is at least one, the bound above
can be written in the stated form of Lemma~\ref{lem:oce_conf}, with
\[
\alpha_t(\epsilon,\delta)
=2L_u\epsilon\sqrt t
+C_{xu}\sqrt{2\log\!\left[
\frac{2C_{\mathcal X}t^{d+1}
\mathcal N(\mathcal B_f,\epsilon,\|\cdot\|_\infty)
(\Delta_\lambda+2)}{\delta}
\right]},
\]
where
$C_{xu}=2L_u+C_u+2L_uB\sqrt{2L_x}$.
Plugging the resolution $\epsilon = T^{-1/2}$ from the main text gives
\[
\alpha_t(T^{-1/2}, \delta_t)
= 2L_u\sqrt{t/T}
+ C_{xu}\sqrt{2\log\!\left[
\frac{2 C_{\mathcal X} t^{d+1} \mathcal{N}(\mathcal{B}_f, T^{-1/2}, \|\cdot\|_\infty)
(\Delta_\lambda+2)}{\delta_t}
\right]}.
\]
\qed

\section{Proof of the Regret Decomposition}
\label{app:regret-decomp}
We first prove an intermediate result on the cumulative regret decomposition. 
\begin{lemma}[Cumulative regret decomposition]
\label{lem:cumu_reg_bound}
With probability at least $1-\delta$,
\begin{equation}
R_T\le2L_uB+2\sum_{t=2}^T\frac{\alpha_t}{\sqrt{t-1}}+\frac{2L_u}{\sqrt{\eta}}\sum_{t=2}^T\beta_t \sigma_t(x_t,w_t)+4BL_u\sqrt{T\log(3/\delta)}.
\end{equation}
\end{lemma}
Write
\[
    r_t:=\operatorname{OCE}^u(f(x^\star,W_{\ProbStar}))-\operatorname{OCE}^u(f(x_t,W_{\ProbStar})).
\]
We prove the one-step bound by adding and subtracting the empirical OCE
terms and using optimism.

Because $f\in\mathcal C_t\cap\mathcal B_f$ on the confidence event,
optimality of $(\tilde f_t,x_t)$ in line~\eqref{alg_line:opt_aux} of Alg.~\ref{alg:rsbo} gives
\[
    \operatorname{OCE}^u(\tilde f_t(x_t,W_{\hat{\Prob}_t}))
    \ge \operatorname{OCE}^u(f(x^\star,W_{\hat{\Prob}_t})).
\]
The uniform empirical-OCE event implies, for any admissible $\tilde{f},x$,
\[
    |\operatorname{OCE}^u(\tilde{f}(x,W_{\hat{\Prob}_t}))-\operatorname{OCE}^u(\tilde{f}(x,W_{\ProbStar}))|
    \le \frac{\alpha_t}{\sqrt{t-1}}.
\]
Consequently,
\[
\begin{aligned}
\operatorname{OCE}^u(f(x^\star,W_{\ProbStar}))
&\le \operatorname{OCE}^u(f(x^\star,W_{\hat{\Prob}_t}))+\frac{\alpha_t}{\sqrt{t-1}}\\
&\le \operatorname{OCE}^u(\tilde f_t(x_t,W_{\hat{\Prob}_t}))+\frac{\alpha_t}{\sqrt{t-1}}\\
&\le \operatorname{OCE}^u(\tilde f_t(x_t,W_{\ProbStar}))+\frac{2\alpha_t}{\sqrt{t-1}}.
\end{aligned}
\]
Thus
\[
    r_t
    \le
    \frac{2\alpha_t}{\sqrt{t-1}}
    +\left[\operatorname{OCE}^u(\tilde f_t(x_t,W_{\ProbStar}))-\operatorname{OCE}^u(f(x_t,W_{\ProbStar}))\right].
\]
Since $u$ is $L_u$-Lipschitz, the OCE itself is $L_u$-Lipschitz in the
sup-norm. Therefore
\[
    \operatorname{OCE}^u(\tilde f_t(x_t,W_{\ProbStar}))-\operatorname{OCE}^u(f(x_t,W_{\ProbStar}))
    \le
    L_u\E_{\ProbStar}\left[|\tilde f_t(x_t,W)-f(x_t,W)|\right],
\]
where $W$ follows the distribution $\ProbStar_W$.

Now we replace the population expectation by the actually observed
covariate. Define
\[
    H_t:=|\tilde f_t(x_t,W)-f(x_t,W)|,
    \qquad
    D_t:=\E_{\ProbStar}[H_t]-H_t(w_t),
\]
where $H_t(w_t)$ represents $|\tilde f_t(x_t,w_t)-f(x_t,w_t)|$.
Because $\tilde f_t$ and $x_t$ are $\mathcal F_{t-1}$-measurable and
$w_t\sim\ProbStar_W$ independently of $\mathcal F_{t-1}$,
\[
    \E[D_t\mid\mathcal F_{t-1}]=0.
\]
Thus $(D_t)$ is a martingale-difference sequence. Moreover,
$\tilde f_t,f\in\mathcal B_f$ and $\sup_z k(z,z)\le1$ imply, by the
reproducing property,
\[
    |\tilde f_t(z)|\le B,
    \qquad
    |f(z)|\le B,
\]
so $0\le H_t\le2B$ and hence $|D_t|\le2B$ (a bound of $4B$ also suffices).
Azuma--Hoeffding therefore gives, with probability at least
$1-\delta/3$,
\begin{equation}
    \sum_{t=2}^T D_t
    \le
    2B\sqrt{2T\log(3/\delta)}.
    \label{eq:martingale_covariate_bound}
\end{equation}
This bound controls the discrepancy between the expected and realized
values of $H_t$ when fresh covariates $w_t$ are drawn.

Finally, on the RKHS confidence event,
\[
\begin{aligned}
|\tilde f_t(z)-f(z)|
&\le|\tilde f_t(z)-\hat f_t(z)|
   +|\hat f_t(z)-f(z)|\\
&\le\frac{2\beta_t}{\sqrt{\eta}}\sigma_t(z),
\end{aligned}
\]
where the first inequality uses $\tilde f_t\in\mathcal C_t$ and the second
uses Lemma~\ref{lem:sncs-pw}. Therefore
\[
    \sum_{t=2}^T H_t(w_t)
    \le
    \frac{2}{\sqrt{\eta}}\sum_{t=2}^T\beta_t \sigma_t(x_t,w_t).
\]
We then intersect these three high-probability events (see the proofs of
Theorem~\ref{thm:sncs}, Lemma~\ref{lem:oce_conf}, and
Eq.~\eqref{eq:martingale_covariate_bound}):
\begin{enumerate}
    \item the RKHS confidence event, with failure probability at most
    $\delta/3$;
    \item the uniform empirical-OCE event, with failure probability at most
    $\delta/3$;
    \item the martingale event controlling the fresh-covariate sampling
    error, with failure probability at most $\delta/3$.
\end{enumerate}
By the union bound, their intersection has probability at least $1-\delta$.
Therefore, combining the preceding inequalities and treating the arbitrary first round
separately, with $r_1\le2L_uB$, yields the claimed cumulative decomposition.

\section{Proof of Theorem~\ref{thm:cumu_reg_bound}}
\label{app:proof-cumu}
Conditioned on the event in Lem.~\ref{lem:cumu_reg_bound}, it gives
\[
\begin{aligned}
R_T
&\le
2L_uB
+2\sum_{t=2}^T\frac{\alpha_t}{\sqrt{t-1}}
+\frac{2L_u}{\sqrt{\eta}}\sum_{t=2}^T\beta_t \sigma_t(x_t,w_t)
+4BL_u\sqrt{T\log(3/\delta)}.
\end{aligned}
\]
Because $\alpha_t$ is nondecreasing by definition,
\[
    \sum_{t=2}^T\frac{\alpha_t}{\sqrt{t-1}}
    \le
    \alpha_T\sum_{r=1}^{T-1}r^{-1/2}
    \le2\alpha_T\sqrt T.
\]
Similarly, $\beta_t$ is nondecreasing, so Cauchy--Schwarz gives
\[
\begin{aligned}
    \frac{1}{\sqrt{\eta}}\sum_{t=2}^T\beta_t \sigma_t(z_t)
    &\le
    \beta_T\sqrt{\frac{T}{\eta}\sum_{t=2}^T \sigma_t^2(z_t)}.
\end{aligned}
\]
It remains to bound the sum of squared posterior standard deviations. We apply similar proof ideas as in \citep{srinivas2012information}.

The matrix determinant lemma (also known as Sylvester's determinant identity; see~\cite{horn2012matrix}) applied to $\sigma_t^2$ gives
\[
\begin{aligned}
\log\det(I_T+\eta^{-1}K_T)
&=\sum_{t=1}^T
\log\left(1+\eta^{-1}\sigma_t^2(z_t)\right).
\end{aligned}
\]
Because $k(z,z)\le1$, we have $0\le\sigma_t^2(z_t)\le1$. For
$u\in[0,1]$,
\[
    \log(1+\eta^{-1}u)
    \ge
    u\log(1+\eta^{-1}).
\]
Hence
\[
\begin{aligned}
\gamma_T
&=\frac12\log\det(I_T+\eta^{-1}K_T)\\
&\ge
\frac12\log(1+\eta^{-1})
\sum_{t=1}^T\sigma_t^2(z_t)
\end{aligned}
\]
Therefore,
\[
    \sum_{t=1}^T \sigma_t^2(z_t)
    \le
    \frac{2\gamma_T}
         {\log(1+\eta^{-1})}.
\]
Substitution into the Cauchy--Schwarz bound gives
\[
    \frac{1}{\sqrt{\eta}}\sum_{t=2}^T\beta_t \sigma_t(z_t)
    \le
    \beta_T
    \sqrt{
      \frac{2T\gamma_T}
           {\log(1+\eta^{-1})}
    }.
\]
All factors depending only on the fixed regularization parameter $\eta$ are
absorbed into the constant. Together with the empirical-OCE term and the
martingale term, this proves the theorem.
\section{Derivation of the Kernel-Specific Rates}
Let $D=d+m$ be the dimension of the
augmented input $z=(x,w)$.

\paragraph{Linear kernel.}
For a finite-dimensional linear kernel, $$
\log\mathcal N_\infty(\mathcal B_f,T^{-1/2})=\mathcal{O}\left(\log\frac{1}{T^{-1/2}}\right)=\mathcal{O}\left(\log T\right).$$ By Thm. 5 in~\cite{srinivas2012information},
    $$
    \gamma_T=\mathcal{O}(\log T). 
    $$
Substitution into Thm.~\ref{thm:cumu_reg_bound} therefore
leads to $R_T=\mathcal{O}(\sqrt T\log T)$ up to problem-dependent constants.

\paragraph{Squared-exponential kernel.}

For the squared-exponential kernel on a compact $D$-dimensional domain, the
standard information-gain estimate~\citep{srinivas2012information} has the form
\[
    \gamma_T=\mathcal{O}((\log T)^{D+1}).
\]
And $  
\log\mathcal N_\infty(\mathcal B_f,T^{-1/2})=\mathcal{O}\left((\log\frac{1}{\epsilon_f})^{D+1}\right)=\mathcal{O}\left((\log T)^{D+1}\right)$~(Example 4,~\cite{zhou2002covering}). 

Since
\[
    \sqrt{T\gamma_T}
    =\mathcal{O}\left(\sqrt T(\log T)^{(D+1)/2}\right),
\]
and $\beta_T$ and the empirical-OCE factor contribute additional logarithmic
terms, the displayed bound in Theorem~\ref{thm:kernel_specific} follows.

\paragraph{Mat\'ern kernel.}
For a Mat\'ern kernel with smoothness parameter $\nu$, the RKHS is equivalent
to a Sobolev space of corresponding smoothness. We use the entropy estimate
from~\citet{edmunds1996function} and~\citet{zhou2008derivative},
\[
    \log\mathcal N_\infty(\mathcal B_f,T^{-1/2})
    =\mathcal{O}\left(T^{D/(2\nu)}\log T\right),
\]
which is an upper bound sufficient for our analysis. The standard information-
gain estimate is
\[
    \gamma_T
    =\mathcal{O}\left(
      T^{\frac{D(D+1)}{2\nu+D(D+1)}}\log T
    \right).
\]
Substituting these two estimates into the general regret theorem gives the
stated Mat\'ern rate. The entropy contribution appears through $\alpha_T$,
whereas the information-gain contribution appears through
$\beta_T\sqrt{T\gamma_T}$. The resulting condition
$\nu>D(D+1)/2$ is a sufficient condition for the displayed polynomial exponent
to be strictly below one; it is not claimed to be necessary.

\vskip 0.2in
\bibliography{sample}
\end{document}